\pdfoutput=1
\documentclass[11pt]{article}
\newif\ifreview
\ifdefined\REVIEWCOPY
  \reviewtrue
\else
  \reviewfalse
\fi

\usepackage[a4paper,margin=25mm]{geometry}
\usepackage[T1]{fontenc}
\usepackage{amsmath}
\usepackage{newtxtext,newtxmath}
\usepackage{graphicx}
\usepackage[font=small,labelfont=bf]{caption}
\usepackage{booktabs}
\usepackage{multirow}
\usepackage[detect-all]{siunitx}
\usepackage{xcolor}
\usepackage{colortbl}
\usepackage{tikz}
\usetikzlibrary{arrows.meta,calc,angles,quotes,decorations.pathreplacing}
\usepackage[natbibapa]{apacite}
\usepackage{url}
\usepackage[hidelinks]{hyperref}
\hypersetup{pdftitle={The Bend Is in the Data: Apparent Beam Elevation Offsets in Six Public LiDAR
  Datasets, Estimated from Gravity}, pdfauthor={Jos\'e Luis Blanco-Claraco}}
\usepackage[capitalize,nameinlink]{cleveref}
\usepackage{setspace}
\usepackage{lineno}
\ifreview
  \linenumbers
\fi

\crefname{figure}{Figure}{Figures}
\Crefname{figure}{Figure}{Figures}

\title{The Bend Is in the Data: Apparent Beam Elevation Offsets in Six Public LiDAR Datasets,
Estimated from Gravity}
\author{Jos\'e Luis Blanco-Claraco\\[2pt]
\small Department of Engineering and CIESOL, University of Almer\'ia, Spain\\
\small \texttt{jlblanco@ual.es}}
\date{}

\begin{document}

\maketitle

\begin{abstract}
LiDAR-inertial odometry (LIO) methods are compared on public datasets whose sensor calibration is
taken as correct. Running five open-source LIO methods on thirteen datasets, we find that on most of
them every method's trajectory bends against gravity into a bowl or a dome, its tilt growing
linearly with distance by a few tenths of a degree per \SI{100}{m}. On six datasets, the bend is set
by the LiDAR unit, not by the method: the published point clouds behave as if every beam elevation
were off by a constant of the unit, 0.075 to 0.24\,deg, which makes flat ground look like a shallow
cone. We measure the bend against the dataset's own accelerometer, without a reference trajectory,
and take as each unit's correction the elevation offset that cancels it. Although the methods'
sensitivities to the offset differ by up to a factor of two, the offsets at which they stop bending
lie within 0.02\,deg of their median (except one method on two units), and held-out sequences
confirm the corrections within 0.02\,deg on six of seven units. On KITTI's raw recordings, the
procedure gives $+0.202$\,deg; earlier work applies 0.205 to 0.22\,deg. On held-out sequences with a
level reference, the corrections reduce the bend on 116 of 118 method-sequence pairs, lower the
absolute position error by more than 3\,\% on 90 of 119 (raising it on 9), and halve the vertical
error. We release the corrections and an open-source tool that writes corrected recordings.

\end{abstract}

\section{Introduction}
\label{sect:intro}

LiDAR and LiDAR-inertial odometry (LIO) methods are compared on public datasets: each method runs
on the published recordings, and its trajectories are scored against the dataset's reference
\citep{sturm2012tum,zhang2018tutorial}. Such comparisons take the published sensor calibration as
correct, so any systematic error left in the data is charged to the methods.

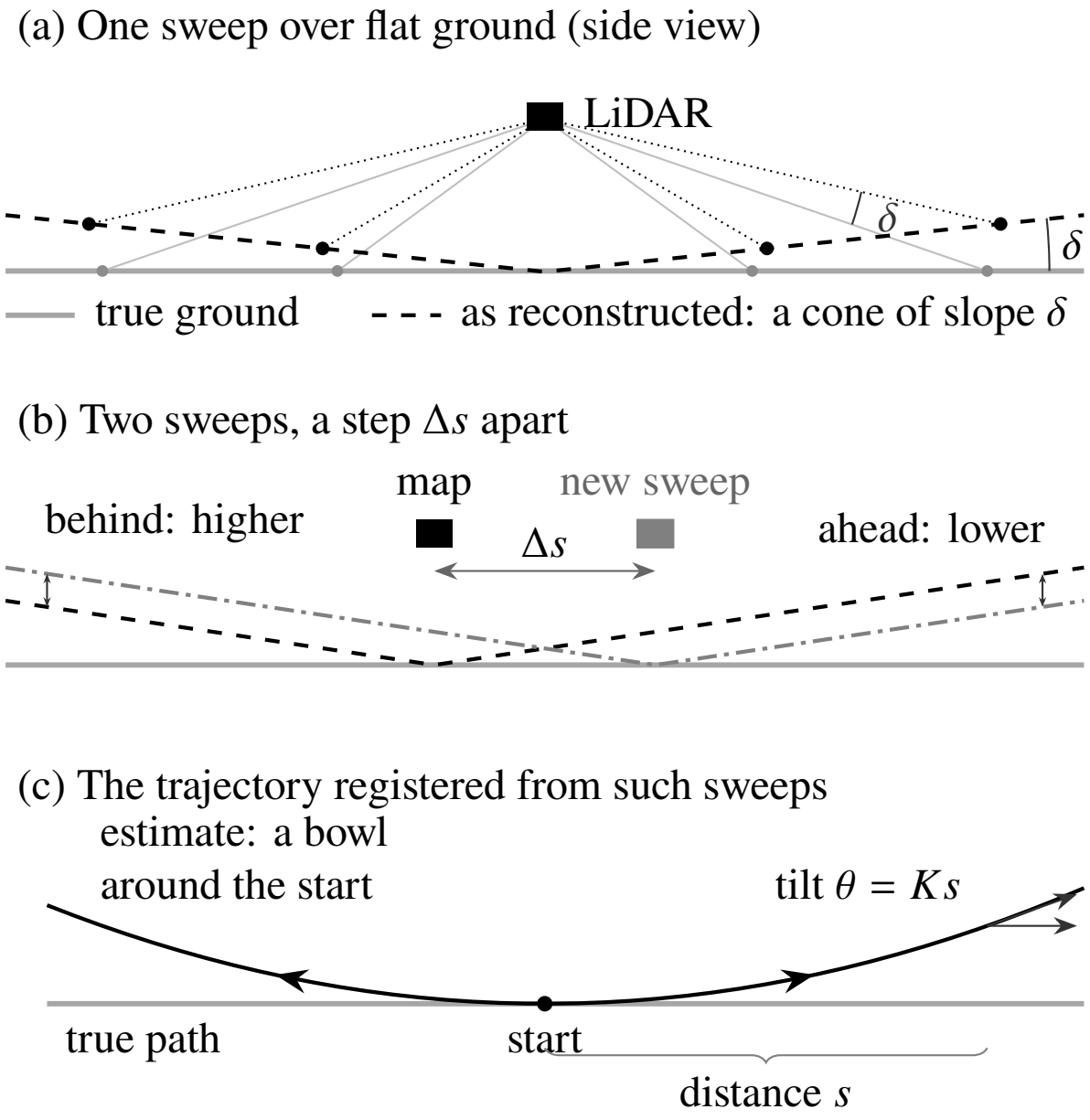
\begin{figure}[t]
\centering
\begin{tikzpicture}[x=1cm,y=1cm,font=\footnotesize,>=Stealth]
  \node[anchor=west] at (-3.95,1.75) {(a) One sweep over flat ground (side view)};
  \draw[line width=1.1pt,black!35] (-3.9,0) -- (3.9,0);
  \coordinate (S) at (0,1.1);
  \foreach \x/\px/\py in {3.2/3.297/0.340, 1.5/1.607/0.163, -1.5/-1.607/0.163, -3.2/-3.297/0.340} {
    \draw[black!25] (S) -- (\x,0);
    \fill[black!45] (\x,0) circle (1.2pt);
    \draw[black,densely dotted] (S) -- (\px,\py);
    \fill[black] (\px,\py) circle (1.4pt);
  }
  \draw[black,thick,dashed] (-3.9,0.404) -- (0,-0.006) -- (3.9,0.404);
  \draw[black!80] (3.65,0) arc[start angle=0,end angle=6,radius=3.65];
  \node at (3.82,0.19) {$\delta$};
  \fill[black] ($(S)+(-0.13,-0.08)$) rectangle ($(S)+(0.13,0.12)$);
  \node[right] at ($(S)+(0.15,0.05)$) {LiDAR};
  \coordinate (P) at (3.2,0);
  \coordinate (Q) at (3.297,0.340);
  \pic[draw,black!80,angle radius=2.35cm,"$\delta$",angle eccentricity=1.1] {angle = P--S--Q};
  \draw[line width=1.1pt,black!35] (-3.9,-0.32) -- (-3.4,-0.32) node[right,black] {true ground};
  \draw[black,thick,dashed] (-1.25,-0.32) -- (-0.75,-0.32)
    node[right,black] {as reconstructed: a cone of slope $\delta$};
  \begin{scope}[yshift=-2.85cm]
    \node[anchor=west] at (-3.95,1.75) {(b) Two sweeps, a step $\Delta s$ apart};
    \draw[line width=1.1pt,black!35] (-3.9,0) -- (3.9,0);
    \draw[black,thick,dashed] (-3.9,0.465) -- (-0.8,0) -- (3.9,0.705);
    \draw[black!50,thick,dash pattern=on 4pt off 1.5pt on 1pt off 1.5pt] (-3.9,0.705) -- (0.8,0) -- (3.9,0.465);
    \fill[black] (-0.93,0.85) rectangle (-0.67,1.05);
    \filldraw[fill=black!50,draw=black!50] (0.67,0.85) rectangle (0.93,1.05);
    \node[above,black] at (-0.8,1.03) {map};
    \node[above,black!60] at (0.8,1.03) {new sweep};
    \draw[black!60,<->] (-0.8,0.68) -- node[above=-1pt,black] {$\Delta s$} (0.8,0.68);
    \draw[{Stealth[length=2pt]}-{Stealth[length=2pt]},black!80] (3.6,0.42) -- (3.6,0.66);
    \node[anchor=south east,align=right] at (3.75,0.75) {ahead: lower};
    \draw[{Stealth[length=2pt]}-{Stealth[length=2pt]},black!80] (-3.6,0.42) -- (-3.6,0.66);
    \node[anchor=south west,align=left] at (-3.75,0.75) {behind: higher};
  \end{scope}
  \begin{scope}[yshift=-5.3cm]
    \node[anchor=west] at (-3.95,1.55) {(c) The trajectory registered from such sweeps};
    \draw[line width=1.1pt,black!35] (-3.6,0) -- (3.9,0);
    \node[below right,black] at (-3.6,0) {true path};
    \draw[black,thick,domain=-3.6:3.9,samples=40] plot (\x,{0.055*\x*\x});
    \foreach \x/\d in {1.9/1, -1.9/-1} {
      \draw[black,thick,->] (\x,{0.055*\x*\x}) -- ({\x+0.05*\d},{0.055*(\x+0.05*\d)*(\x+0.05*\d)});
    }
    \node[anchor=south west,black,align=left] at (-3.35,0.62) {estimate: a bowl\\around the start};
    \fill[black] (0,0) circle (1.6pt) node[below=1pt] {start};
    \coordinate (T) at (3.2,0.5632);
    \draw[black!80,->] (T) -- ($(T)+(0.65,0)$);
    \draw[black!80,->] (T) -- ($(T)+(0.65,0.229)$);
    \node[anchor=east] at ($(T)+(-0.05,0.3)$) {tilt $\theta = K s$};
    \draw[black!50,decorate,decoration={brace,mirror,amplitude=3pt}] (0,-0.32) -- (3.2,-0.32)
      node[midway,below=2pt,black] {distance $s$};
  \end{scope}
\end{tikzpicture}
\caption{How a uniform elevation error bends the trajectory (side views, exaggerated). (a) If the
published elevation of every beam is too high by $\delta$, every return is rotated upward by
$\delta$ about the sensor, in the vertical plane of its beam, keeping its range. The flat ground
becomes a cone of slope $\delta$ around the sensor: a point at horizontal distance $x$ is raised
by about $x\delta$. (b) After a step $\Delta s$, the new sweep sees the ground ahead from closer
and places it lower than the map does, and the ground behind higher, by about
$\delta\,\Delta s$; aligning the sweep with the map tilts its pose. (c) The tilt grows with the
distance $s$ from the start, $\theta = Ks$, and the trajectory becomes a bowl around its start
($K>0$; a dome if $\delta<0$). Adding $d_0=-\delta$ to the elevation of every point removes the
bend.}
\label{fig:cone}
\end{figure}

One such error is well known. The scans of the KITTI odometry benchmark \citep{geiger2012kitti}
are routinely corrected in elevation when they are loaded: by 0.22\,deg in IMLS-SLAM
\citep{deschaud2018imls}, and by 0.205\,deg in later systems such as KISS-ICP
\citep{vizzo2023kissicp}. Without that correction, the trajectories bend. We show that KITTI is
not an exception. Running five open-source LIO methods on thirteen public datasets under one
protocol, we found that on most datasets the trajectories of all methods bend against gravity:
their tilt grows linearly with the distance from the start, so the estimated trajectory is a
shallow bowl or dome around it (\cref{fig:cone}). The bend is a few tenths of a degree per
\SI{100}{m}, enough for several meters of vertical error over a kilometer. Its sign and size
follow the LiDAR unit: every method bends the same way on every sequence of a unit, two units of
the same model bend in opposite directions, and so do two LiDARs on one robot, on the same path.

This points to the data. A uniform error in the published beam elevation angles makes flat
ground look like a shallow cone (\cref{fig:cone}a), and registering each new cone against a map
built from earlier ones tilts every new pose a little, always in the same direction. Other
distortions of the clouds could also bend flat ground, such as a range bias at grazing incidence.
What we estimate is the uniform elevation offset that cancels the bend, which is what a user of
the recordings needs, whatever the origin of the distortion. Loop closures cannot reveal the
error, because a bent trajectory agrees with itself at every revisit. Gravity can: the
accelerometer of the recording measures where down is, and the tilt of the trajectory against it
grows with distance.

We turn this observation into a calibration procedure that needs no reference trajectory, and
apply it to the public datasets where the bend is a constant of the LiDAR unit. Our contributions
are:
\begin{itemize}
\item a measure of the bend of a trajectory against the recording's own accelerometer, and
evidence, over five methods and thirteen datasets, that on six of the datasets the bend is set by
the LiDAR unit (\cref{sect:method.bend,sect:results.bend});
\item an estimate, from gravity alone, of the apparent elevation offset of a unit, the one that
cancels the bend, checked in three ways: five methods whose sensitivities to the offset differ by
a factor of 1.5 to 2 agree on it; held-out sequences give the same offset; and on the raw
recordings of KITTI, not one of the thirteen datasets but the one sensor with a
published correction, it recovers that correction from the accelerometer
(\cref{sect:method.model,sect:results.nulls,sect:results.kitti});
\item corrections for seven LiDAR units of six datasets, and their effect on every method on
held-out sequences (\cref{sect:results.effect});
\item an open-source tool \citep{lidarbagcorrection} that applies the corrections to write
corrected copies of the recordings, so that other methods can be evaluated on corrected data.
\end{itemize}

\section{Related work}
\label{sect:related}

\emph{Intrinsic calibration of multi-beam LiDARs.} A spinning multi-beam LiDAR reports each
point from a per-beam table of elevation angles, azimuth offsets, range offsets and beam origins.
Errors in that table were first studied on the Velodyne HDL-64E, by static calibration against
planar targets or scenes \citep{glennie2010hdl64,atanacio2011lidar,muhammad2010calibration}, and
later without targets, by making the cloud of a moving sensor as crisp or as planar as possible
\citep{levinson2014unsupervised,sheehan2012selfcalib,nouira2016pointcloud}. On the VLP-16, the
benefit of a geometric calibration was offset by a long-term drift in the ranges of individual
lasers \citep{glennie2016vlp16}. Continuous-time LiDAR-IMU calibration can estimate intrinsic
parameters of the LiDAR together with the extrinsics, from a recording with rich motion
\citep{lv2022oalicalib}. The range error of laser scanners also grows with the incidence angle
\citep{soudarissanane2011scanning}, which could distort flat ground at grazing angles. These calibration
methods need the sensor itself, a calibration scene or recording,
or an accurate trajectory, and they estimate many parameters. Our setting is different: only the
published recordings exist, the sensor and its scene are out of reach, and we estimate a single
parameter, a uniform offset of the elevation angles, which is the one that bends trajectories.

\emph{The KITTI elevation correction.} The 0.22\,deg of IMLS-SLAM \citep{deschaud2018imls} and the
0.205\,deg of later systems \citep{vizzo2023kissicp} are values for one sensor, the Velodyne
HDL-64E of KITTI. We are not aware of a check of other public datasets for the same error. Our
procedure finds the correction without a reference trajectory, from the recording's
accelerometer; on KITTI's raw recordings, it gives $+0.202$\,deg, close to the loaders' value.

\emph{Gravity and drift in odometry evaluation.} The absolute position error after an $\mathrm{SE}(3)$
alignment \citep{umeyama1991,zhang2018tutorial} absorbs a constant tilt of the trajectory but not one that grows with distance, which appears as
vertical error. The four-degree-of-freedom alignment common for inertial odometry
\citep{zhang2018tutorial} keeps gravity, so it absorbs neither. Recent work argues for metrics
beyond a single aligned error, such as the consistency of the reported covariance
\citep{ronning2026scoring} and drift measures \citep{daum2026curvature}. The rotation error per
length of the KITTI benchmark \citep{geiger2012kitti} is a drift measure per distance too, but
against a reference trajectory. The bend $K$ we use is a drift measure against gravity, which
needs no reference trajectory. Methods that constrain the vertical, such as ground-plane constraints in
LeGO-LOAM \citep{shan2018lego} or gravity terms from the IMU, can hide part of the bend, but not
its cause.

\section{Method}
\label{sect:method}

We use a few terms throughout. A \emph{unit} is one physical LiDAR of one dataset; two units of the
same model can need different corrections, just as two cameras of the same model need their own
intrinsic calibration. A \emph{dose} $d$ is an angle added to the elevation of every point of a
recording, and a \emph{corrected copy} is a recording with a dose applied. A comparison has two
\emph{arms}: a method run on the published recording, and the same method, with the same
settings, run on the copy. A \emph{pair} is one method on one sequence, run in both arms. The
\emph{null} of a method is the dose at which its trajectory stops bending, and the
\emph{correction} of a unit is the median of the nulls of five methods
(\cref{sect:method.estimation}). The \emph{gravity reference} of a sequence is its accelerometer,
used as in \cref{sect:method.bend}; we call it weak where it leaves a large standard error of
$K$.

\subsection{The bend against gravity}
\label{sect:method.bend}

The bend $K$ of an estimated trajectory is the rate at which its tilt against gravity grows with
horizontal displacement, in every direction: a trajectory with bend $K$ lies on a paraboloid of
curvature $K$. We report it in degrees per \SI{100}{m}, positive for a bowl. It is measured against the recording's own accelerometer, so it needs no reference
trajectory and applies to any method that outputs poses.

The trajectory is cut into blocks of \SI{20}{s}. In each block $j$, the specific force
$\mathbf{f}$ measured by the accelerometer, rotated into the body frame of the estimate, is
expressed in the estimate's world frame with the estimated attitude $\mathbf{R}$, and the
acceleration $\mathbf{a}$ of the estimated trajectory (the second derivative of its positions) is
subtracted:
\begin{equation}
\mathbf{u}_j = \Big\langle \big(\mathbf{R}\,\mathbf{f} - \mathbf{a}\big) / g \Big\rangle_j .
\end{equation}
This block mean is the up direction measured by the accelerometer, in the world frame of the
estimate; it would be vertical if the estimate were level. Its horizontal components give the tilt
of the estimate's frame against gravity, $\boldsymbol{\tau}_j = -[u_x, u_y]^\top / u_z$. We fit the
tilt, by least squares with Huber weights, as a linear function of the horizontal position $\mathbf{p}_j$ of the block (centered on the
mean position), plus a constant world tilt $\mathbf{c}$ and a constant tilt $\mathbf{b}$ of the
accelerometer in the body frame, which turns with the block attitude $\mathbf{R}_j$:
\begin{equation}
\boldsymbol{\tau}_j = K\,\mathbf{p}_j + \mathbf{c} + [\mathbf{R}_j]_{2\times 2}\,\mathbf{b}.
\label{eq:bend}
\end{equation}
A tilt that grows linearly with position in every direction is the gradient of the paraboloid
$z = K\,\lVert\mathbf{p}\rVert^2/2$: a bowl for $K>0$ and a dome for $K<0$. The constant terms
absorb the leveling error at the start and any misalignment or constant bias of the accelerometer,
so that $K$ captures only a tilt that grows with distance. A bias that drifts during the recording
can leak into $K$; \cref{sect:appendix.imubias} bounds this effect. $K$ is fitted in radians per
meter and reported in degrees per \SI{100}{m}, on trajectories with at least four blocks. Its
standard error is a delete-one-group jackknife over ten contiguous groups of blocks (single blocks
when there are fewer than ten). Since no position reference is used, this error grows when
the platform accelerates for long stretches, or when the trajectory spans few blocks or a small
area. Where it matters, we keep $K$ only if its standard error is at most 0.5\,deg per
\SI{100}{m}, and call such a bend \emph{resolved}. For scale, the curvature of the Earth is about
0.0009\,deg per \SI{100}{m}. Where a reference trajectory with attitude exists, the same field
fitted to the tilt of the estimate against the reference attitude, pose by pose, gives the
\emph{bend against the reference attitude}; we use it as a check, and on the KITTI odometry
benchmark, which has no IMU stream.

The accelerometer does not need to resolve the elevation error directly, because the odometry
amplifies it: an offset becomes a tilt that grows by $\gamma$ times the offset per \SI{100}{m}
(\cref{eq:dose}), that is, 0.2 to 0.9\,deg per \SI{100}{m} for an offset of 0.1\,deg at the gains
measured here (\cref{tab:nulls}). Within a block, the noise and vibration of the accelerometer
average out, and the acceleration of the platform is removed with that of the estimate, so the
block means scatter about the fitted field by 0.03\,deg (median over the trajectories scored;
0.24\,deg at the 90th percentile). The precision of $K$ is therefore set by the trajectory rather
than by the accelerometer, and that of a null is about the standard error of $K$ divided by the
gain.

The acceleration removed is that of the origin of the trajectory, so the lever arm between it and
the accelerometer is not modeled. With the lever arm of each recording (\cref{tab:lever}), $K$
changes by at most 0.022\,deg per \SI{100}{m} on the trajectories of the seven corrected units,
and their corrections by at most 0.006\,deg. The change is larger on the hand-held and aerial rigs
of other datasets, which turn faster: up to 0.14\,deg per \SI{100}{m} on NTU VIRAL, within the
standard error of $K$ of those runs.

\subsection{Elevation error model}
\label{sect:method.model}

A spinning LiDAR places each return along the direction given by the azimuth of the shot and the
elevation of its beam. If the published elevation of every beam is off by the same $\delta$, a
return at range $r$ is displaced by about $r\delta$ normal to the beam: the offset rotates every
return about the sensor by $\delta$, in the vertical plane of its beam. A horizontal plane around
the sensor, rotated by $\delta$ in every such plane, is seen as a cone of slope $\delta$
(\cref{fig:cone}a). Registering such a sweep against a map built from earlier ones tilts the new
pose a little, and the tilt accumulates with distance (\cref{fig:cone}b,c).

We correct a recording by adding a dose $d$ to the elevation of every point, about the origin of
its beam, keeping its range and azimuth. We model the bend of a method as linear in the dose:
\begin{equation}
K(d) = \gamma\,(d - d_0).
\label{eq:dose}
\end{equation}
The gain $\gamma$, in degrees per \SI{100}{m} per degree of dose, is a property of the method: how
strongly its registration follows the cones.
The null $d_0$ is the dose at which its trajectory stops bending. If the cause is in the input,
every method must null at the same $d_0 = -\delta$, whatever its gain. This is the test of the
model: the methods differ in their registration, maps and estimators, and their gains differ by a
factor of 1.5 to 2. A bend $K_c$ common to all methods but not caused by the input, for instance
from the gravity reference of the sequence, would shift each null by $-K_c/\gamma$. With gains this
close, the test bounds such a term only loosely, so we also measure the null on held-out
sequences, whose gravity references are independent (\cref{sect:results.nulls}).

In a corrected copy only the coordinates of the points change: every other field of every message
is identical, and no method changes its code or configuration. The copies were written with an
open-source tool \citep{lidarbagcorrection}, and each copy was checked against its source on
about 50 clouds with an independent implementation of the correction (largest difference
\SI{0.008}{mm}, the float32 rounding of the coordinates).

\subsection{Estimation without a reference trajectory}
\label{sect:method.estimation}

For each LiDAR unit, one fit sequence and a set of held-out test sequences were fixed before any
run on a corrected copy (\cref{tab:units}); the test sequences are not used in the estimation.
On the fit sequence, every method runs on the published recording ($d=0$) and on a copy dosed
near the null. The dose of that copy is the null of MOLA-LIO-CV, the method run first, rounded
to 0.005\,deg (on Odyssey, the unrounded $+0.107$\,deg); it only places the copy near the nulls.
A method also runs a copy at half the dose if one of its runs fails, or if its bend on the dosed
copy keeps the sign and more than 60\,\% of its bend on the published recording, so that its null
lies far beyond the dose. MOLA-LIO-CV runs
this third copy on every unit, to test the linearity of \eqref{eq:dose}; DLIO runs it on GrandTour
by the rule, and FAST-LIO2 on the VBR car as an extra check.

A weighted line through each method's $(d, K)$ points gives its null $d_0 = -K(0)/\gamma$ and,
by the delta method, its uncertainty. The weight of a point is the inverse of the squared
standard error of its $K$ plus a replicate term: the change in $K$ of MOLA-LIO-CV when one noise
parameter changes by 0.1\,\% (0 to 0.014\,deg per \SI{100}{m}, depending on the unit). With two
points the line is exact and the weights do not matter; the linearity of those methods is
assumed, not tested. A unit counts as measurable if the null of MOLA-LIO-CV is known to better
than half its value; all seven units pass.

The correction of the unit is the median of the five nulls. Two spreads measure how well it is
known: the standard deviation of the five nulls, and the spread of the null between sequences of
the unit. The second comes from the held-out runs (\cref{sect:results.effect}): each method runs
every test sequence at $d=0$ and at the unit's correction $d_c$, and the two points give its null
on that sequence, $d_c\,K(0)/(K(0)-K(d_c))$. The uncertainty of the correction combines in
quadrature the standard deviation of the five nulls and the standard deviation, over the test
sequences, of the median held-out null of each sequence.

\subsection{Use of generative AI}
\label{sect:method.ai}

This work used Claude Code, an agentic coding tool by Anthropic, with Claude models (Claude Opus
5.5 in its final stages), under the author's direction. It was used to write and run the scripts
that ran the odometry methods on the published recordings and on their corrected copies and scored
the trajectories; to write the analysis, figure and table scripts; to draft and edit the text; and
to search the literature and check the references. The author reviewed and verified all content,
analyses and references, and takes full responsibility for them.

\section{Experimental setup}
\label{sect:setup}

\subsection{Datasets and LiDAR units}
\label{sect:setup.data}

We measured the bend on the twelve public datasets of an LIO benchmark \citep{blanco2026molalio},
which cover cars, a legged robot, hand-held rigs, backpacks, off-road vehicles and a drone, and on
FoMo \citep{boxan2026fomo}. \Cref{tab:units} lists the seven LiDAR units that were corrected,
those whose bend is a constant of the unit (\cref{sect:results.bend}): the car of Odyssey \citep{kurda2026odyssey}, the car and the
backpack of VBR \citep{brizi2024vbr}, the legged robot of GrandTour \citep{tuna2026grandtour}, the
hand-held rig of Newer College 2020 \citep{ramezani2020newer}, the off-road vehicle of FoMo, and the
ATV of MCD \citep{nguyen2024mcd}. Five of them have a \emph{level} reference, one that does not
bend with the LiDAR, since it comes from an RTK/INS solution, a total station, GNSS positions, or
a registration to a surveyed scan or map (\cref{tab:units}). FoMo's reference is GNSS positions with no published check of their
accuracy; the benchmark leaves FoMo out for that reason, and we report it separately where it
weighs on a pooled number. The reference of VBR is a bundle adjustment of the clouds of the same
LiDAR, constrained by RTK-GPS positions, and its attitude bends against gravity on seven of the
eight sequences: by $+0.23$ to $+1.22$\,deg per \SI{100}{m} on three car sequences (the fourth,
ciampino\_train0, is level) and by $-0.36$ to $-1.09$ on the four backpack sequences. On the two
campus sequences its positions bend with its attitude, so it cannot judge the vertical error. On
VBR we therefore score the horizontal error and the tilt against the attitude of the dataset's INS,
which the methods do not receive.

\begin{table}[t]
\centering
\caption{The seven corrected LiDAR units. Seq.: sequences of the unit scored against gravity;
Test: held-out sequences run on corrected copies.$^{b}$}
\label{tab:units}
\scriptsize
\setlength{\tabcolsep}{2.5pt}
\resizebox{\ifdim\width>\linewidth\linewidth\else\width\fi}{!}{%
\begin{tabular}{@{}llllrr@{}}
\toprule
Dataset, LiDAR & Platform & Reference & Fit sequence & Seq. & Test \\
\midrule
Odyssey, OS1-128 & car & RTK/INS & innercity1 & 13 & 7 \\
VBR, OS1-64 & car & LiDAR BA$^{a}$ & campus\_train1 & 4 & 2 \\
VBR, OS0-128 & backpack & LiDAR BA$^{a}$ & pincio\_train0 & 4 & 3 \\
GrandTour, Hesai XT32 & legged & total station & eth-1 & 4 & 3 \\
Newer College 2020, OS1-64 & hand-held & ICP to laser scan & 01 & 2 & 1 \\
FoMo, RoboSense Ruby Plus & off-road & GNSS & 2024-11-21 & 12 & 11 \\
MCD, OS1-128 & ATV & survey map & ntu\_day\_01 & 3 & 2 \\
\bottomrule
\end{tabular}}\\[2pt]
\raggedright\scriptsize $^{a}$Bundle adjustment of the same LiDAR's clouds with RTK-GPS; its
attitude bends against gravity. $^{b}$Not run on corrected copies: five Odyssey sequences, and VBR
ciampino\_train1, kept in reserve as a second fit sequence for the car.
\end{table}

\subsection{Methods}
\label{sect:setup.methods}

We ran five open-source LIO methods with different registration, maps and estimators:
CIO-LIO \citep{ciolio2026}, an open-source derivative of RKO-LIO \citep{malladi2026rkolio} with a
voxel map of running surface statistics; DLIO \citep{chen2023dlio}, with continuous-time motion
correction and a geometric observer; FAST-LIO2 \citep{xu2022fastlio2}, an iterated error-state
Kalman filter over an incremental k-d tree; GLIM \citep{koide2024glim}, a fixed-lag smoother over
voxelized generalized-ICP factors; and MOLA-LIO \citep{blanco2026molalio,blanco2026molaliocode},
a fixed-lag smoother with IMU preintegration over a map of points and voxel statistics, built on
the LiDAR odometry framework of \citet{blanco2025mola}. MOLA-LIO is the author's method. It also
ran as MOLA-LIO-CV, which keeps its front end, IMU motion correction, map and configuration, but
replaces the smoother with the framework's constant-velocity predictor, which integrates the IMU
readings when they are available; it has no bias states. The gravity nulls of
\cref{sect:results.nulls} use MOLA-LIO-CV in place of MOLA-LIO. In the effect on held-out
sequences, the five methods are those listed above; MOLA-LIO-CV is shown as a variant and left out
of every pooled number.

All methods read the same input, extrinsic calibration and time offsets through one harness, and
are scored identically. The wrappers pass each point cloud to the method as recorded, with the
published coordinates, and the IMU messages unchanged \citep{blanco2026molawrappers}. To check
that the wrappers do not cause the bend, the four baselines (all methods but MOLA-LIO) were also
built from the upstream commits that their wrappers use, and run through their own ROS front ends
on Odyssey innercity1, on the published recording and on the copy at $+0.107$\,deg. Their bends
match those of the wrappers within 0.004\,deg per \SI{100}{m} (1.2 standard errors) on both
recordings: $-0.29$ to $-0.51$ on the published recording, $+0.02$ to $+0.06$ on the copy. Their
APE matches within \SI{3}{cm}, except DLIO on the copy (0.40 against \SI{0.34}{m}): its upstream
node stamps each pose about \SI{58}{ms} later than the wrapper, and with its stamps moved back by
that much, its trajectory lies within \SI{2}{cm} RMS of the wrapper's.

The baselines run their upstream parameters, with a few choices by platform type (voxel size, map
extent and range limits; \cref{tab:params}), which set their gains (\cref{sect:discussion}). Each
method uses one configuration on every sequence of a unit and in both arms of every comparison, so
published and corrected recordings differ only in their point coordinates. Every method ran twice
in each arm on two Odyssey sequences and gave identical trajectories, except FAST-LIO2, whose runs
differ by a few millimeters of APE. A run is thus repeatable, but it can be sensitive to small
changes of its input. For MOLA-LIO, the horizontal APE of three runs on one VBR sequence, two of them
with a change of 0.1 to 1\,\% in two noise parameters, spans 2.1 to 2.2\,\%, and a
0.1\,\% change in one parameter moved its horizontal error on the VBR backpack's fit sequence from
0.9 to \SI{2.1}{m}. This sensitivity was not measured for the other methods. We count a change of
the APE within $\pm3$\,\% as no change. This band is a convention, not a measured noise floor:
single runs can move by more, so we report counts and means over many pairs rather than single
comparisons.

\subsection{Metrics}
\label{sect:setup.metrics}

Besides the bend $K$ (\cref{sect:method.bend}), we report the absolute position error (APE): the
root mean square of the position error after an $\mathrm{SE}(3)$ alignment of the estimate to the
reference \citep{umeyama1991}, with the estimate interpolated at the reference stamps. The
horizontal APE and the vertical ($z$) error are its components. On VBR, whose reference bends, the
$z$ error is taken after removing a best-fit quadratic surface in the horizontal coordinates, and
the tilt against the INS is the robust RMS of the tilt of the \SI{20}{s} block means against the
INS attitude, before the bend is fitted. A run fails when it covers less
than 90\,\% of the reference path, when its path length is more than twice or less than half
that of the reference, or when its APE exceeds both a ceiling per dataset (5 to \SI{60}{m}) and
2\,\% of the path; the comparisons use only the sequences that a method passes in both arms.
Four passing pairs have errors of 10 to \SI{90}{m} in both arms (three methods on Odyssey
tunnel1, DLIO on VBR ciampino\_train0); they are counted, and leaving them out changes the
pooled geometric means below by at most 0.005.

\section{Results}
\label{sect:results}

\Cref{tab:summary} summarizes the main result: the effect of each unit's correction on its
held-out sequences. The rest of this section builds up to it.

\begin{table}[t]
\centering
\caption{Summary of the effect on the held-out sequences, over the five methods (corrections:
\cref{tab:nulls}). Pairs: method-sequence pairs that pass in both arms. $|K|$: median over pairs
of the size of the bend (deg per \SI{100}{m}), published $\rightarrow$ corrected. APE
$-$/$=$/$+$: pairs whose APE falls by more than 3\,\%, changes by at most 3\,\%, or rises by more
than 3\,\% on the corrected copy. Ratio: corrected over published, geometric mean (below 1:
better). $^{a}$The reference bends with the LiDAR: the verdict is the tilt against the INS
attitude; the horizontal APE is given for reference. $^{b}$KITTI's raw recordings, a sensor with a
published correction (\cref{sect:results.kitti}): five methods as run, MOLA-LIO-CV in place of
MOLA-LIO, against the GPS/INS of the recording; not pooled.}
\label{tab:summary}
\scriptsize
\setlength{\tabcolsep}{3pt}
\begin{tabular}{@{}lrcrrr@{}}
\toprule
 & & & \multicolumn{2}{c}{APE} & \\
\cmidrule(lr){4-5}
Unit & Pairs & $|K|$ & $-$/$=$/$+$ & Ratio & $z$ ratio \\
\midrule
Odyssey & 35 & 0.39\,$\rightarrow$\,0.04 & 11/16/8 & 0.93 & 0.58 \\
GrandTour & 15 & 0.20\,$\rightarrow$\,0.07 & 12/2/1 & 0.85 & 0.63 \\
Newer College 2020 & 5 & 0.42\,$\rightarrow$\,0.05 & 5/0/0 & 0.82 & 0.46 \\
FoMo & 54 & 0.22\,$\rightarrow$\,0.02 & 53/1/0 & 0.79 & 0.51 \\
MCD ATV & 10 & 0.99\,$\rightarrow$\,0.01 & 9/1/0 & 0.78 & 0.13 \\
\midrule
\textit{Pooled} & 119 & 0.29\,$\rightarrow$\,0.03 & 90/20/9 & 0.84 & 0.48 \\
\textit{Pooled, no FoMo} & 65 & 0.40\,$\rightarrow$\,0.04 & 37/19/9 & 0.88 & 0.46 \\
\midrule
VBR car$^{a}$ & 10 & 0.44\,$\rightarrow$\,0.05 & \multicolumn{2}{l}{horizontal: 1.07} & tilt: 0.28 \\
VBR backpack$^{a}$ & 15 & 0.65\,$\rightarrow$\,0.28 & \multicolumn{2}{l}{horizontal: 1.18} & tilt: 0.72 \\
\midrule
KITTI raw$^{b}$ & 32 & 0.69\,$\rightarrow$\,0.03 & 28/0/4 & 0.58 & 0.17 \\
\bottomrule
\end{tabular}

\end{table}

\subsection{The bend on the published recordings}
\label{sect:results.bend}

\begin{figure}[t]
\centering
\includegraphics{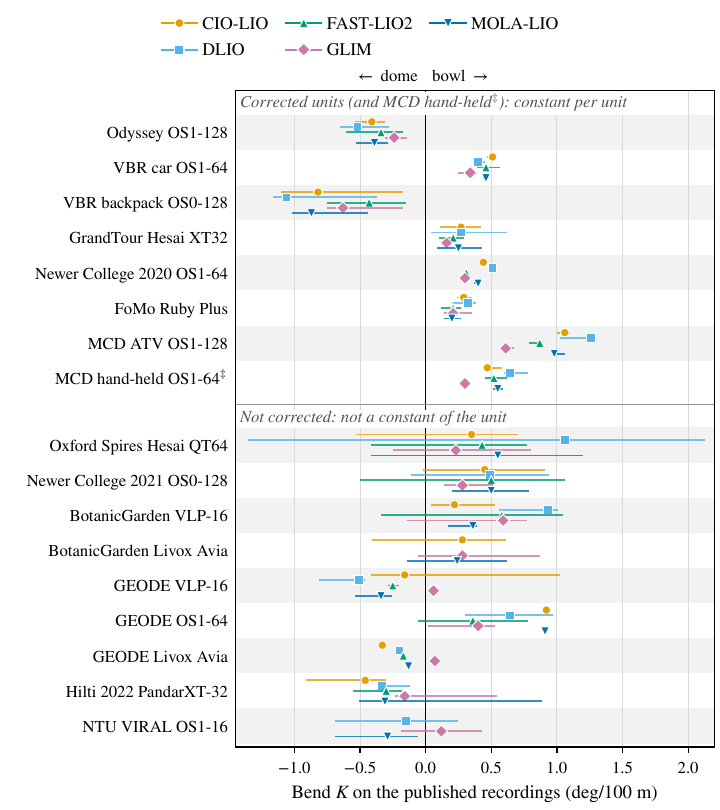}
\caption{Bend $K$ against gravity on the published recordings, per LiDAR unit and method: median
(marker) and range (line) over the sequences that the method passes; positive: a bowl. Upper
group: the seven corrected units, and $^{\ddagger}$the hand-held rig of MCD, not part of the
calibration campaign; every method bends every sequence of a unit the same way. Lower group: units
whose bend varies between sequences (\cref{sect:results.uncorrected}), with $K$ kept only where its
standard error is at most 0.5\,deg per \SI{100}{m}. Numbers in \cref{tab:bend}.}
\label{fig:bend}
\end{figure}

On the published recordings, the bend is a few tenths of a degree per \SI{100}{m}, and its sign
does not depend on the method (\cref{fig:bend}). On the 48 sequences of the eight units of these six datasets (the seven corrected units and the
hand-held rig of MCD), every method that passes a sequence bends the same way on it, and all sequences of
a unit bend the same way: the Odyssey car and the VBR backpack are domes, the other units bowls.
The median bend of a method on one of these units ranges in size from 0.16 (GLIM on GrandTour) to
1.26\,deg per \SI{100}{m} (DLIO on the ATV of MCD). The hand-held rig of MCD, an OS1-64, is also
a bowl for every method on all six of its sequences (medians of 0.30 to 0.64); it meets the same
criterion as the corrected units, but it was not run on corrected copies, and its correction is
left for future work.

Three observations point to the sensor rather than the methods:
\begin{itemize}
\item The bend scales with distance, not with time or speed: on Odyssey innercity1, the bend of
one method is $-0.69$\,deg per \SI{100}{m} over the parts driven at about \SI{2.1}{m/s} and $-0.65$
over those at \SI{6.9}{m/s}. Errors of stamping or of motion correction would scale with speed.
\item Units of the same model bend in opposite directions: the OS1-128 of Odyssey is a dome and
that of MCD a bowl. On one GrandTour mission, with the same path, scene and method, the trajectory
from the Hesai XT32 is a bowl and the one from the robot's second LiDAR is a dome. A bias of the
methods, or of a sensor model, would have one sign.
\item On KITTI, whose scans are corrected in elevation when loaded, the trajectories are level
against the reference attitude (within $\pm0.03$\,deg per \SI{100}{m} for MOLA-LIO-CV on all eleven
sequences); without the correction, ten of the eleven become domes for every method that passes
them (\cref{sect:results.kitti}).
\end{itemize}

The bend is measured against the accelerometer that the methods also fuse, so a fault of this
gravity reference would bend every method alike. Two checks argue against such a fault. First, on Newer College 2021
park, the dataset's reference attitude does not bend against the same accelerometer
($+0.02\pm0.02$\,deg per \SI{100}{m}), while the five methods form bowls of $+0.32$ to $+0.53$ there.
Second, on the datasets of the lower group of \cref{fig:bend}, the rotation and clock offset that
bring the accelerometer into the body frame of the trajectories agree with those that align the
gyroscope with the angular rate of the trajectories, within 3.2\,deg and \SI{18}{ms}, on the 388
of 434 runs where the two rates correlate above 0.98; a fixed rotation does not change $K$ anyway
\eqref{eq:bend}.

\subsection{Units left uncorrected}
\label{sect:results.uncorrected}

On the other datasets the bend is not a constant of the unit, although on no sequence do two
methods bend in opposite directions beyond their errors. On 54 sequences of Oxford Spires
\citep{tao2025spires}, Newer College 2021 \citep{zhang2021multi}, BotanicGarden \citep{liu2024botanic},
GEODE \citep{chen2025geode}, Hilti 2022 \citep{zhang2023hiltioxford} and NTU VIRAL
\citep{nguyen2022ntuviral}, at least two methods have a resolved bend. On 41 of them all bend the
same way, and on the other 13 every bend of the minority sign is within twice its standard error
of zero. Among the unresolved bends (standard error above 0.5\,deg per \SI{100}{m}), DLIO's runs on two
BotanicGarden Livox sequences are domes of $-18$ and $-4.7$\,deg per \SI{100}{m}, where the other
methods form bowls.

Between sequences, the bend of these units varies too much to be explained by one angle. On Oxford Spires, where
MOLA-LIO-CV also ran on dosed copies, its null moves between sequences ($-0.05$ to $-0.15$\,deg)
and with its map representation, and christ-church-03 is a dome for all five methods ($-1.35$ to
$-0.25$\,deg per \SI{100}{m}), against the reference attitude too, while the methods form bowls on
the other twelve sequences (with mixed signs on one). On BotanicGarden
every resolved bend is a bowl, but from about zero to 1\,deg per \SI{100}{m} between sequences.
Hilti 2022 is a dome in the median for every method, but two methods form bowls on single
sequences,
and its single sweeps show no cone. The three LiDARs of GEODE differ: the OS1-64 gives bowls, while the
VLP-16 and the Livox Avia are domes for four of the five methods. NTU VIRAL, an aerial platform
with a 16-beam LiDAR, has no consistent sign, and TIERS \citep{li2022tiers} cannot be scored: its sequences are too
short or stay within \SI{13}{m}. A single angle removes only part of such bends, which points to
a distortion that depends on range or incidence, or that differs between beams, so these units
were not corrected.

\subsection{Nulls and corrections}
\label{sect:results.nulls}

\begin{figure*}[t]
\centering
\includegraphics[width=\textwidth]{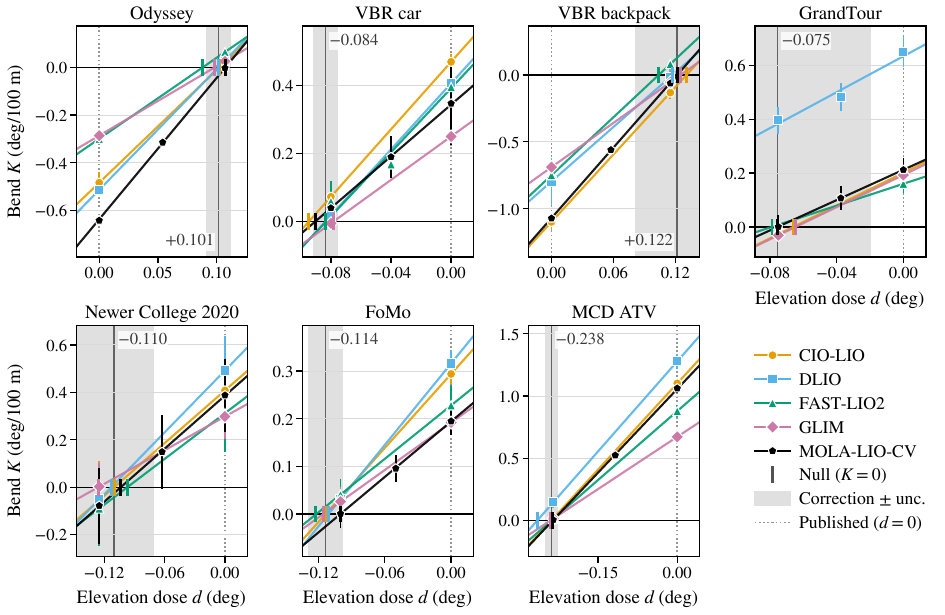}
\caption{Bend against elevation dose on the fit sequence of each unit. Each method ran on the
published recording ($d=0$, dotted) and on one or two corrected copies (points: $K$ with its
jackknife standard error; lines: weighted fits). The slopes (gains) differ by a factor of 1.5 to 2
between methods, yet the lines cross $K=0$ (ticks) at nearly the same dose. Gray band and value:
the unit's correction, the median of the five nulls, $\pm$ its uncertainty (\cref{tab:nulls}). On
GrandTour the DLIO line crosses zero outside the plot, at $-0.19$\,deg (extrapolated).}
\label{fig:dose}
\end{figure*}

\begin{figure}[t]
\centering
\includegraphics{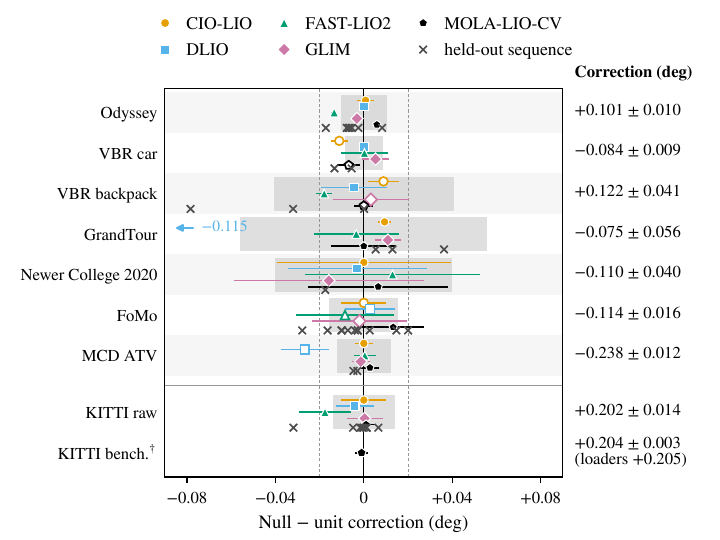}
\caption{Nulls against the unit's correction. Colored markers: null of each method on the unit's
fit sequence, with its standard error (hollow: more than 0.005\,deg beyond the doses run; arrow:
off the scale). Crosses: held-out sequences, each the median over the five methods of the null
given by the two arms of its pairs. Gray: the uncertainty of the correction; dashed: $\pm0.02$\,deg.
Right: the correction, to be added to the published elevation of every point. KITTI raw: its raw
recordings, fit on sequence 09. $^{\dagger}$KITTI odometry benchmark: null of
MOLA-LIO-CV on sequence 05 against the reference attitude (no IMU stream), minus the
$+0.205$\,deg that the KITTI loaders apply.}
\label{fig:nulls}
\end{figure}

On every unit, the lines of the five methods cross zero together (\cref{fig:dose,fig:nulls}).
Linearity is tested where a method has three doses. MOLA-LIO-CV, with three doses on every unit,
deviates from its line by at most 0.006\,deg per \SI{100}{m}, with $\chi^2$ per degree of
freedom 0.7 or less, and DLIO on GrandTour lies on a line too. FAST-LIO2 on the VBR car deviates more,
by 0.04\,deg per \SI{100}{m} ($\chi^2$ of 1.4 with one degree of freedom, not significant), and its
trajectory slips horizontally on both dosed copies. For the other methods the line through two points is assumed. The
nulls of all methods lie at most 0.03\,deg beyond the doses run, except DLIO on GrandTour
(\cref{tab:nulls}).

\begin{table*}[t]
\centering
\caption{Gravity null of each method on the fit sequence of each unit (deg), and the correction of
the unit, the median of the five nulls, to be added to the published elevation of every point.
$^{\dagger}$More than 0.005\,deg beyond the doses run. $^{a}$Smallest and largest gain of the five
methods, (deg per \SI{100}{m}) per deg. $^{b}$Standard deviation of the five nulls. $^{c}$Median of
the two-point nulls of all held-out pairs of the unit [range of the per-sequence medians], over
the five methods of the effect evaluation. $^{d}$$\pm$ the standard deviations between methods and
between held-out sequences, in quadrature; Newer College 2020: the uncertainty of a single null
(see text). $^{e}$KITTI's raw recordings: fit on sequence 09, median of five nulls; set apart as a
sensor with a published correction. $^{f}$Five methods as run, MOLA-LIO-CV in place of MOLA-LIO.
$^{g}$Odometry benchmark, sequence 05, against the reference attitude (no IMU stream).}
\label{tab:nulls}
\scriptsize
\setlength{\tabcolsep}{2.5pt}
\resizebox{\ifdim\width>\linewidth\linewidth\else\width\fi}{!}{
\begin{tabular}{@{}l*{5}{r}crrr@{}}
\toprule
 & \multicolumn{5}{c}{Null on the fit sequence (deg)} & & & & \\
\cmidrule(lr){2-6}
Unit & CIO-LIO & DLIO & FAST-LIO2 & GLIM & MOLA-LIO-CV & Gains$^{a}$ & SD$^{b}$ & Held-out$^{c}$ & \textbf{Correction}$^{d}$ \\
\midrule
Odyssey & $+0.102$ & $+0.101$ & $+0.088$ & $+0.098$ & $+0.107$ & 2.9 to 5.9 & 0.007 & $+0.096$ {\scriptsize $[+0.084, +0.110]$} & $\mathbf{+0.101\pm0.010}$ \\
VBR car & $-0.095$$^{\dagger}$ & $-0.084$ & $-0.083$ & $-0.078$ & $-0.091$$^{\dagger}$ & 3.2 to 4.9 & 0.007 & $-0.095$ {\scriptsize $[-0.097, -0.089]$} & $\mathbf{-0.084\pm0.009}$ \\
VBR backpack & $+0.131$$^{\dagger}$ & $+0.117$ & $+0.104$ & $+0.125$$^{\dagger}$ & $+0.122$$^{\dagger}$ & 5.5 to 8.8 & 0.010 & $+0.089$ {\scriptsize $[+0.043, +0.122]$} & $\mathbf{+0.122\pm0.041}$ \\
GrandTour & $-0.066$ & $-0.190$$^{\dagger}$ & $-0.079$ & $-0.065$ & $-0.075$ & 2.0 to 3.3 & 0.054 & $-0.060$ {\scriptsize $[-0.070, -0.039]$} & $\mathbf{-0.075\pm0.056}$ \\
Newer College 2020 & $-0.110$ & $-0.113$ & $-0.097$ & $-0.126$ & $-0.104$ & 2.4 to 4.4 & 0.011 & $-0.128$ & $\mathbf{-0.110\pm0.040}$ \\
FoMo & $-0.114$$^{\dagger}$ & $-0.111$$^{\dagger}$ & $-0.122$$^{\dagger}$ & $-0.116$$^{\dagger}$ & $-0.100$ & 1.7 to 2.8 & 0.008 & $-0.118$ {\scriptsize $[-0.142, -0.094]$} & $\mathbf{-0.114\pm0.016}$ \\
MCD ATV & $-0.238$ & $-0.265$$^{\dagger}$ & $-0.238$ & $-0.240$ & $-0.236$ & 2.8 to 4.8 & 0.012 & $-0.242$ {\scriptsize $[-0.243, -0.241]$} & $\mathbf{-0.238\pm0.012}$ \\
\midrule
KITTI raw, HDL-64E$^{e}$ & $+0.202$ & $+0.198$ & $+0.185$ & $+0.203$ & $+0.203$ & 2.5 to 4.4 & 0.008 & $+0.200$$^{f}$ {\scriptsize $[+0.170, +0.209]$} & $\mathbf{+0.202\pm0.014}$ \\
KITTI benchmark & -- & -- & -- & -- & $+0.204\pm0.003^{g}$ & & & & loaders: $+0.205$ \\
\bottomrule
\end{tabular}
}
\end{table*}

The gains differ by a factor of 1.5 to 2 between methods on the same unit, from 2.9 to 5.9 (deg per
\SI{100}{m}) per degree on Odyssey and from 1.7 to 2.8 on FoMo, while the nulls agree: in every
unit, the five nulls lie within 0.02\,deg of their median, except DLIO on two units. On GrandTour,
DLIO bends three times as much as the others on the published fit sequence, and its line crosses
zero far outside the doses run. Without it, the four nulls span 0.014\,deg, and the uncertainty
of the correction would be $\pm0.017$\,deg instead of $\pm0.056$: the median is robust to that
null, but the standard deviation is not. On MCD, DLIO nulls
0.027\,deg from the median, and the other four within 0.003\,deg of it.

\emph{Held-out sequences.} Each method also ran every test sequence at the unit's correction
(\cref{sect:results.effect}), and the two arms of each pair give a null for that sequence
(\cref{sect:method.estimation}), with a gravity reference independent of the fit sequence's. The
median over all pairs of a unit lies within 0.02\,deg of its correction on six units, and
0.033\,deg below it on the VBR backpack (\cref{tab:nulls,fig:nulls}). The per-sequence nulls
scatter by 0.001 to 0.016\,deg (standard deviation) on six units, the most on GrandTour, whose
heap-1 sequence has a weak gravity reference and stops bending at $-0.039$\,deg, about half the
correction, and by 0.040\,deg on the VBR backpack, from $+0.043$ on spagna\_train0 to $+0.122$. The backpack is thus the unit closest to failing the
criterion of a constant of the unit; its uncertainty, $\pm0.041$\,deg, is four times the spread
between methods.

\emph{A common bend.} A bend $K_c$ common to the methods, not caused by the input, would make the
nulls of a unit fall on a line in $1/\gamma$ (\cref{sect:method.model}). Fitting that line on each
fit sequence, $K_c$ is within 1.5 standard errors of zero on six units, and $+0.079\pm0.036$\,deg per
\SI{100}{m} on Odyssey, where the line's intercept would put the correction at $+0.119\pm0.008$\,deg
instead of $+0.101$. The held-out sequences of Odyssey, with their own gravity references, null at
$+0.096$ in the median ($+0.084$ to $+0.110$), which supports the median of the five nulls.

The correction belongs to the unit, not to the model: the two OS1-128 units, of Odyssey and MCD,
need corrections of opposite sign, and so do the two units of VBR. All corrections but MCD's are
0.075 to 0.122\,deg, of the order of KITTI's; MCD's, 0.238\,deg, is about twice the largest of the
others. The held-out copies of the VBR car were written at $-0.083$\,deg, the median before MOLA-LIO-CV
was run again with its final map, 0.001\,deg from the final $-0.084$. MOLA-LIO-CV's nulls come from its dual-layer map, except on Odyssey, where its point-layer
map was run on all doses; on the two VBR units, its null moves by 0.010 to 0.012\,deg between the
two maps, a measure of how much the map of one method can move its null.

On Newer College 2020, most of the standard error of each null comes from the gravity reference
of the fit sequence, which all methods share. The spread of the five nulls then understates the
uncertainty, so the unit takes the uncertainty of a single null, $\pm0.04$\,deg. The dataset's
reference attitude gives a second check, although it is built by registering the same LiDAR to a
terrestrial laser scan. Nulled against it instead of the accelerometer, four methods stop bending
at $-0.15$ to $-0.16$\,deg (GLIM: $-0.20\pm0.06$), 0.04 to 0.05\,deg from the gravity value; the
difference is common to the methods and within the uncertainty. The held-out sequence stops bending at
$-0.128$, between the two. The difference is consistent with a drift of the accelerometer, the IMU
inside the LiDAR: against the reference trajectory, its tilt changes by about 1\,deg in the first
minutes of the recording, as the reading of an IMU that is warming up does
(\cref{sect:appendix.imubias}). With a drift term in the fit, linear in time or a warm-up, the
correction becomes $-0.130$ to $-0.145$\,deg, between the held-out
and the reference values and within the uncertainty of the unit; the same term moves the
corrections of the other units by at most 0.007\,deg.

\emph{Single sweeps.} A test that needs no trajectory, fitting the slope of the ground around the
sensor in single sweeps, agrees with the sign of the bend on the units where the slope is
significant. Its magnitudes, however, agree with the gravity nulls only within a factor of 0.5 to
4, it shows no cone on Hilti 2022, and two implementations of it disagree on the uncorrected KITTI
scans. We do not use it.

\subsection{Validation on KITTI}
\label{sect:results.kitti}

KITTI, which is not among the thirteen datasets above, is the
one sensor with a published correction, found empirically on the scans of its odometry benchmark: 0.205\,deg in KISS-ICP and CT-ICP
\citep{vizzo2023kissicp,dellenbach2022ct}, 0.22\,deg in IMLS-SLAM \citep{deschaud2018imls}. The
benchmark's sequences 00 to 10 are cut from KITTI's raw recordings, which also hold the
accelerometer and gyroscope of the car's GPS/INS at \SI{100}{Hz}; sequence 03 has no raw
recording. We converted the raw scans of the other ten sequences, with the time of each point and
the IMU stream (\cref{sect:appendix.kittiraw}), and ran the full procedure on them, each method
with its settings for the Odyssey car and the extrinsics of the recording. The fit sequence is 09,
which starts at \SI{2.7}{m/s} and has no gap in the IMU stream; six of the other nine start at 7.5
to \SI{14.8}{m/s}, where some methods fail to start, and three have gaps of about \SI{1.6}{s} in
the IMU stream. The five methods null at $+0.185$ to $+0.203$\,deg (\cref{tab:nulls,fig:nulls}).
The correction, $+0.202\pm0.014$\,deg, is 0.003\,deg from the 0.205 of the loaders and 0.018 from the
0.22 of IMLS-SLAM, and the held-out sequences null at $+0.200$ in the median ($+0.170$ to $+0.209$
per sequence). Against the attitude of the GPS/INS instead of the accelerometer, the five nulls
move by at most 0.006\,deg. This checks the whole procedure, with the accelerometer as the
reference and several methods, against a correction found on different data, with other methods.

On the held-out raw sequences, 32 of the 45 pairs pass in both arms (\cref{tab:summary}; per
sequence: \cref{tab:kitti_raw}). The corrected copies take the median $|K|$ from 0.69 to
0.03\,deg per \SI{100}{m}, lower the APE by more than 3\,\% on 28 pairs and raise it on 4, and
reduce the vertical error to 0.17 of its value on the uncorrected recordings. The other 13 pairs fail in both arms: at the start at
speed (CIO-LIO on 00, 01 and 04, MOLA-LIO-CV on 01 and 04, DLIO on 04), at the gaps of the IMU
stream (FAST-LIO2 and DLIO on 00, 02 and 05; three of these runs are stopped at the memory cap of
the harness), and FAST-LIO2 on 01. The APE rises for CIO-LIO on 02,
05 and 06, and for MOLA-LIO-CV on 06, whose bend is measured on six blocks and overshoots to
$+0.49$\,deg per \SI{100}{m} on the copy.

The published corrections were found on the scans of KITTI's odometry benchmark, which are already compensated for
the motion during the sweep with the trajectory of the GPS/INS \citep{dellenbach2022ct}, have no
per-point times, and come without an IMU stream. On the first scan of sequence 04, the
benchmark and the raw recording hold the same points, those of the benchmark being moved by a median of
0.08\,m in front of the car and 0.54\,m behind it. With no accelerometer, the bend of sequence 05
was nulled against the attitude of the benchmark's reference poses, from its GPS/INS, with one
method: MOLA-LIO-CV gives $+0.204\pm0.003$\,deg. On the eleven sequences of the KITTI benchmark, DLIO, GLIM and MOLA-LIO-CV are worse on the
uncorrected scans (without the elevation correction) than on the corrected ones on 10 or 11 of
them, by 1.75 to 2.27 times in APE (geometric mean; \cref{tab:kitti}). CIO-LIO diverges in one arm or the other on most sequences, so its ratios (uncorrected
worse on 4 of 6, geometric mean 0.85) say little, and FAST-LIO2 fails in both arms on nine of the
eleven. On sequence 04, a straight drive of about \SI{400}{m}, the uncorrected scans give a bowl ($+0.29$
to $+0.46$\,deg per \SI{100}{m} for the four methods that pass it) instead of a dome, and the
correction brings it to zero; we have no explanation for the sign there. On the KITTI benchmark, which has no IMU stream,
MOLA-LIO-CV runs with its constant-velocity prediction and the baselines receive a synthetic
stationary IMU reading before each scan, the same in both arms: every method runs, in effect, as
LiDAR-only odometry. These pairs test the scan correction within each method and do not rank the methods.

\begin{table}[t]
\centering
\caption{KITTI odometry benchmark: scans as corrected in elevation by the usual loaders (corr.)
and uncorrected (uncorr.), within each method (per sequence: \cref{tab:kitti_seq}). Uncorr.\
worse: of the sequences that both arms pass, those on which the uncorrected scans give the larger
APE. APE ratio: uncorrected over corrected, geometric mean and
median. Bend: median against the reference attitude (deg per \SI{100}{m}). FAST-LIO2 fails nine
sequences in both arms and is left out.}
\label{tab:kitti}
\scriptsize
\setlength{\tabcolsep}{4.5pt}
\begin{tabular}{@{}lccccc@{}}
\toprule
 & & \multicolumn{2}{c}{APE, uncorr. / corr.} & \multicolumn{2}{c}{Bend $K$} \\
\cmidrule(lr){3-4} \cmidrule(lr){5-6}
Method & Uncorr.\ worse & Geo.\ mean & Median & Uncorr. & Corr. \\
\midrule
CIO-LIO & 4/6 & \num{0.85} & \num{1.68} & $-0.77$ & $0.00$ \\
DLIO & 10/11 & \num{1.75} & \num{1.51} & $-0.76$ & $+0.09$ \\
GLIM & 11/11 & \num{1.92} & \num{1.54} & $-0.69$ & $+0.03$ \\
MOLA-LIO-CV & 11/11 & \num{2.27} & \num{2.00} & $-0.75$ & $0.00$ \\
\bottomrule
\end{tabular}

\end{table}

\subsection{Effect on held-out sequences}
\label{sect:results.effect}

\begin{figure*}[t]
\centering
\includegraphics[width=\textwidth]{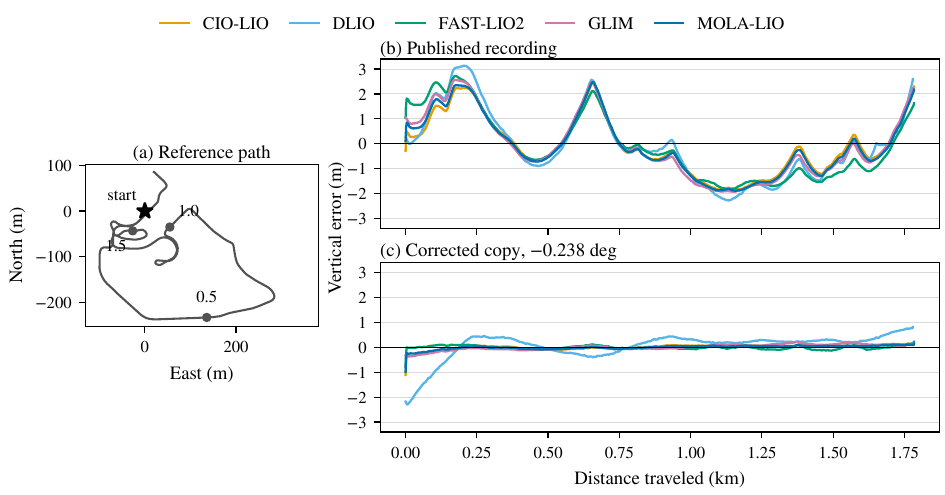}
\caption{What the bend does to one trajectory: MCD ntu\_day\_10, held out, the sequence with the
largest median vertical error on the published recording among those with a level reference that
all five methods pass.
(a) Reference path; labels: distance traveled (km). (b) Vertical error after the $\mathrm{SE}(3)$
alignment of the APE, on the published recording: 1.2 to \SI{1.4}{m} RMS, with the same shape for
every method. The alignment fits a tilted plane through the bowl, so the error changes sign along
the path instead of growing from the start. (c) The same on the copy corrected by the unit's
correction, $-0.238$\,deg: 0.08 to \SI{0.13}{m} RMS, and \SI{0.65}{m} for DLIO, whose error is
largest near the start.}
\label{fig:zerr}
\end{figure*}

\begin{figure*}[t]
\centering
\includegraphics[width=\textwidth]{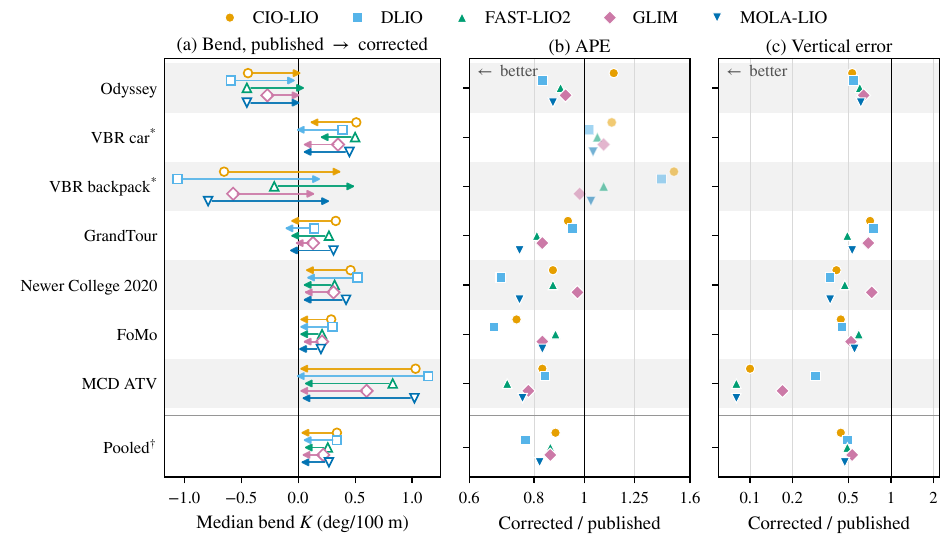}
\caption{Effect of the correction on the held-out sequences of each unit, each method compared
with itself. (a) Median bend $K$ on the published recording (open marker) and on the corrected copy
(arrow head). (b) APE and (c) vertical error, corrected over published (geometric mean over the
sequences that the method passes in both arms; left of 1: better). $^{\dagger}$Pooled over the 24
held-out sequences of the five units with a level reference; in (a), median $|K|$. $^{*}$VBR
(faded): its reference is built from the same LiDAR and bends with it; (b) gives the horizontal
APE, (c) is left out, and the verdict is the tilt against the INS attitude (\cref{tab:summary}).
MOLA-LIO-CV, a variant, is in \cref{tab:effect}.}
\label{fig:effect}
\end{figure*}

On the held-out sequences of each unit, every method ran on the published recording and on its
copy at the unit's correction, with nothing else changed. \Cref{tab:summary} summarizes the effect
per unit, \cref{fig:effect} per unit and method, and \cref{tab:effect} gives the numbers.
\Cref{fig:zerr} shows what the bend does to one trajectory.

On the five units whose reference is level, the correction removes most of the bend: $|K|$ falls
on 116 of the 118 method and sequence pairs with a bend in both arms, its median from 0.29 to
0.03\,deg per \SI{100}{m}; the two exceptions overshoot on GrandTour (MOLA-LIO on heap-1, DLIO on
con-1, from $+0.04$ to $-0.43$). The APE falls by more than 3\,\% on 90 of the 119 pairs, changes by at
most 3\,\% on 20, and rises by more than 3\,\% on 9; its geometric mean ratio (corrected over published) is 0.84.
Most of the improvement is vertical: the ratio is 0.48 for the $z$ error and 0.95 for the
horizontal APE. Per
sequence, the median ratio over the five methods is below 1 on 22 of the 24 sequences. FoMo, whose
reference is GNSS positions of unknown accuracy, holds 54 of the 119 pairs, and every method
improves there; without it, the APE falls by more than 3\,\% on 37 of 65 pairs and rises on 9
(ratio 0.88), and the $z$ error ratio is 0.46. Every method improves: in alphabetical order, the
APE of CIO-LIO, DLIO, FAST-LIO2, GLIM and MOLA-LIO is lower on the copy, by any amount, on
18 of 24, 22 of 23, 23 of 24, 19 of 24 and 22 of 24 sequences, with geometric mean ratios of
0.88, 0.77, 0.86, 0.86 and 0.82. On MCD the $z$ error falls 3 to
13 times. These pairs are not independent: the five pairs of a sequence share its scene and
reference.

\emph{Where the error rises,} the added error is mostly horizontal:
\begin{itemize}
\item On Odyssey, CIO-LIO and GLIM improve on only 3 and 2 of the 7 sequences. On forestroad1, the
longest, the horizontal APE of the four baselines rises by 5 to 42\,\% (their APE by 1.6 to
30\,\%); on tunnel1, CIO-LIO
goes from 0.86 to \SI{2.89}{m} of horizontal error while its $z$ error falls by 61\,\%. On
parkinggarage2 and 3, the $z$ error rises by 8 to 15\,\% for every method (GLIM: 53\,\% on
parkinggarage3) while $K$ goes to about zero: the vertical drift there does not follow the beam
elevation.
\item On GrandTour heap-1, whose gravity reference is weak, $K$ changes sign for every method:
$+0.09$ to $+0.14$\,deg per \SI{100}{m} on the published recording, $-0.12$ to $-0.03$ on the copy,
consistent with its held-out null near half the unit's correction. The APE still falls for every
method but CIO-LIO (\SI{5}{mm} worse, horizontally).
\item On the ATV of MCD, the horizontal APE of CIO-LIO, DLIO and FAST-LIO2 rises on ntu\_day\_10,
by 1 to 19\,\%, while their $z$ error falls 2 to 18 times.
\end{itemize}

\emph{A prediction on Newer College 2020.} Before the runs, we wrote down what the dataset's
reference implies: since the correction ($-0.110$\,deg) stops short of the reference's zero
($-0.15$ to $-0.16$\,deg), the errors against it should improve only in part. Every method
improves, in APE (ratios 0.69 to 0.97) and in $z$ error (0.37 to 0.73); the bend against
gravity falls to $+0.04$ to $+0.07$\,deg per \SI{100}{m}, and the bend against the reference
attitude stops at $+0.11$ to $+0.16$, as predicted.

\emph{VBR,} whose reference bends, is judged by the tilt against the INS attitude. On the car,
that tilt falls for all five methods on both sequences (ratio 0.28), and $K$, $+0.32$ to
$+0.57$\,deg per \SI{100}{m} on the published recordings, is $-0.02$ to $+0.29$ on the copies. The
horizontal APE does not follow: it rises on 8 of the 10 pairs. On ciampino\_train0, whose reference
is level, it rises by 1 to 20\,\%, while the $z$ error against the level reference falls for three
methods and rises for FAST-LIO2 and DLIO; DLIO is 88 to \SI{94}{m} off in both arms there, but passes the failure
rule, and its pair is counted. We have no explanation for the rise on that sequence. On the
backpack, the tilt against the INS falls on 13 of 15 pairs (ratio 0.72), the horizontal APE rises
on 11 of 15, and every method changes sign: from domes of $-1.06$ to $-0.21$\,deg per \SI{100}{m}
in the median to bowls of $+0.15$ to $+0.50$, larger than the published bend for FAST-LIO2. The
held-out nulls say the same: the backpack's correction is too large for its test sequences
(\cref{sect:results.nulls}). The rise of the horizontal error may come from a reference built from
the clouds of the same LiDAR, or from the sensitivity of the runs to small changes of their input
(\cref{sect:setup.methods}); we cannot tell which.

\emph{Rankings.} The configurations of the methods are not equally tuned to these datasets, so we
compare each method only with itself. Still, the correction can change the order of the methods: the method with
the lowest APE (horizontal on VBR) changes on 12 of the 29 held-out sequences, nine of them on
FoMo, where the methods that bend more improve more. The rank correlation between the orders before
and after the correction (median Kendall $\tau$ per unit) is 0.60 to 1.00, and 0.40 on the
backpack, whose reference bends.

The audit behind this work also found small rotation and time offsets on several rigs; none of
them changes the bend (\cref{tab:other}).

\section{Discussion}
\label{sect:discussion}

\emph{What the bend does to evaluations.} The $\mathrm{SE}(3)$ alignment of the APE absorbs a
constant tilt, but a tilt that grows with distance stays in the error, mostly as vertical error.
On the units corrected here, the correction cut the vertical error of the methods by about half,
and by up to 13 times on MCD (\cref{tab:effect}; \cref{fig:zerr} shows one sequence). Each method is charged for an error of the
input, by an amount that depends on how strongly it follows the cones of each sweep. A rough
argument gives the size of the gain: a step $\Delta s$ shifts the cone by about $\delta\,\Delta s$
(\cref{fig:cone}b), a tilt of the order of $\delta\,\Delta s/r$ for points matched at a typical
range $r$, so $\gamma$ is of the order of $100\,\mathrm{m}/r$ (deg per \SI{100}{m}) per deg. The
measured gains, 1.7 to 8.8, correspond to 11 to \SI{60}{m}, the shortest on the backpack and the
longest on the off-road vehicle; the voxel sizes and range limits of a method then change its
gain. The bend cannot be detected by revisiting a place, since a bent trajectory agrees with itself at
every revisit, nor in the horizontal error alone. It can be detected against gravity, with no
reference trajectory, so any recording with an accelerometer can be checked.

\emph{References inherit the error.} The reference of VBR is a bundle adjustment of the clouds of
the same LiDAR, and its attitude bends like the estimates on the published data. A reference built
from the same sensor cannot arbitrate an error of that sensor; checking its attitude against
gravity, as done here, shows whether it bends. The references of Newer College 2020 and MCD also come
from registering the same LiDAR, to a laser scan or a survey map, which ties them to the surveyed
scene; their attitude may still carry part of the error of single sweeps.

\emph{What is and is not shown.} We show that the published point clouds of seven units contain a
distortion that a uniform elevation offset cancels for five methods, and we estimate that offset.
We do not show that the elevation table of the sensors is wrong: a range bias that depends on the
incidence angle, or a step of the drivers or of the processing of the recordings, could produce a
similar cone. Three facts narrow down the cause. Units of the same model need corrections of opposite
sign, which rules out a bias of the model. A constant range offset is not enough: in an exploratory
run on Odyssey innercity1, \SI{4}{cm} of range moved $K$ by only 0.15\,deg per \SI{100}{m}, against
6 per degree of elevation. Finally, the drivers' known omissions, the beam origin and the per-laser
vertical offsets of the VLP-16, explain only a few hundredths of a degree (\cref{tab:other}). The
datasets most likely publish the clouds as the sensor and its driver deliver them, with the
manufacturer's calibration; the corrections apply to the recordings as published, whatever the
origin of the error. Two checks would settle it: comparing the elevation of each ring, recomputed
from the published coordinates, with the sensor's calibration table where the recording includes
it; and registering single sweeps to the surveyed scenes of Newer College 2020 and MCD with the
elevation offset as an unknown.

\emph{Limitations.} The model is a single angle per unit. It reduces the bend on the seven units of
\cref{tab:nulls}, but the VBR backpack overshoots on its test sequences, and on other units the
bend varies between sequences; those units are not corrected, and their bend remains in any
evaluation on them. The corrections are estimated from the behavior of odometry methods, not
measured on the sensors. All five methods register sweeps to planes or distributions in a local
map, and a bias common to all of them would move every null alike. The agreement of nulls with gains up to two times apart bounds such a bias only loosely
(\cref{sect:results.nulls}), and the
map of one method moves its null by up to 0.012\,deg. A registration that follows the cones more
weakly can null at a different dose: in an exploratory run, a point-to-point registration of MOLA-LIO-CV,
with a gain four times smaller, nulled at $+0.150$ instead of $+0.107$\,deg on Odyssey innercity1.
The held-out nulls, with independent gravity references, and KITTI, where five methods agree with
the published correction within 0.02\,deg (\cref{sect:results.kitti}), argue that the common bias is small for the methods
used here, although the KITTI correction was also found by tuning registration-based odometry.
Linearity in the dose was tested for one method on every unit and assumed for most others. We did not run a placebo copy
at zero dose or a copy at the opposite dose, which would measure each method's noise floor and
double the bend. Each unit was fitted on one sequence, and the gravity reference is weak where the
platform accelerates for long stretches or moves in a small area, or while the accelerometer warms
up, as on Newer College 2020 (\cref{sect:appendix.imubias}). Finally, the error metrics of the
effect evaluation are pooled over pairs that share scenes and references, and FoMo, whose GNSS
reference has no published accuracy, holds almost half of them.

\emph{Recommendations.} For dataset authors: check the bend of a few trajectories against the
recording's accelerometer before release, and publish the elevation table that produced the
clouds. For evaluations: report the vertical error, or the bend $K$, next to the APE, and run
methods on corrected copies where a correction is known. To measure a correction on a new
recording, start the drive after the IMU has warmed up, some minutes after power-on. The tool that
writes the copies is publicly available \citep{lidarbagcorrection}.

\section{Conclusion}
\label{sect:conclusion}

On most public LiDAR datasets that we tested, the trajectories of five LIO methods bend against
gravity, by a few tenths of a degree per \SI{100}{m}, with a sign and size that, on six of them,
are set by the LiDAR unit. For seven units of these six datasets, the published clouds behave as if
every beam elevation were off by 0.075 to 0.24\,deg, an offset that we estimate from gravity alone
as the dose at which every method stops bending, and that held-out sequences confirm within
0.02\,deg on six units. On KITTI's raw recordings, the same procedure recovers the published
correction: $+0.202$ against 0.205\,deg. On the held-out sequences of the five units with a level
reference, the corrected recordings reduce the bend on 116 of 118 method and sequence pairs, and
lower the APE by more than 3\,\% on 90 of 119 while raising it on 9. Since the distortion is in the data, it affects any method evaluated on these recordings, although
the offset that cancels it was measured with methods that register to planes or distributions. We release the corrections (\cref{tab:nulls}); with the
open-source tool that writes corrected copies \citep{lidarbagcorrection}, methods can be compared on
corrected data.

\section*{Data availability statement}

The recordings analyzed are public and cited in \cref{sect:setup}. The corrections estimated for
each LiDAR unit are listed in \cref{tab:nulls}, and the open-source tool that writes corrected
copies of the recordings is available at \url{https://github.com/MOLAorg/lidar_bag_correction}
\citep{lidarbagcorrection}. The per-run results behind the tables and figures are available at
\url{https://doi.org/10.5281/zenodo.25377795} \citep{blanco2026benddata}.

\section*{Conflict of interest statement}

The author develops MOLA-LIO, one of the five methods evaluated, and the open-source tool that
writes the corrected recordings, and declares no other conflict of interest.

\bibliographystyle{apacite}
{\raggedright\bibliography{refs}}

\begin{thebibliography}{}

\bibitem [\protect \citeauthoryear {%
Atanacio-Jim{\'e}nez%
\ \protect \BOthers {.}}{%
Atanacio-Jim{\'e}nez%
\ \protect \BOthers {.}}{%
{\protect \APACyear {2011}}%
}]{%
atanacio2011lidar}
\APACinsertmetastar {%
atanacio2011lidar}%
\begin{APACrefauthors}%
Atanacio-Jim{\'e}nez, G.%
\BCBT {}\ \BOthersPeriod {.}
\end{APACrefauthors}%
\unskip\
\newblock
\APACrefYearMonthDay{2011}{}{}.
\newblock
{\BBOQ}\APACrefatitle {{LIDAR} {Velodyne} {HDL-64E} Calibration Using Pattern
  Planes} {{LIDAR} {Velodyne} {HDL-64E} calibration using pattern
  planes}.{\BBCQ}
\newblock
\APACjournalVolNumPages{International Journal of Advanced Robotic
  Systems}{8}{5}{70--82}.
\newblock
\begin{APACrefDOI} \doi{10.5772/50900} \end{APACrefDOI}
\PrintBackRefs{\CurrentBib}

\bibitem [\protect \citeauthoryear {%
Blanco-Claraco%
}{%
Blanco-Claraco%
}{%
{\protect \APACyear {2025}}%
}]{%
blanco2025mola}
\APACinsertmetastar {%
blanco2025mola}%
\begin{APACrefauthors}%
Blanco-Claraco, J\BPBI L.%
\end{APACrefauthors}%
\unskip\
\newblock
\APACrefYearMonthDay{2025}{}{}.
\newblock
{\BBOQ}\APACrefatitle {A Flexible Framework for Accurate {LiDAR} Odometry, Map
  Manipulation, and Localization} {A flexible framework for accurate {LiDAR}
  odometry, map manipulation, and localization}.{\BBCQ}
\newblock
\APACjournalVolNumPages{The International Journal of Robotics
  Research}{44}{9}{1553--1599}.
\newblock
\begin{APACrefDOI} \doi{10.1177/02783649251316881} \end{APACrefDOI}
\PrintBackRefs{\CurrentBib}

\bibitem [\protect \citeauthoryear {%
Blanco-Claraco%
}{%
Blanco-Claraco%
}{%
{\protect \APACyear {2026}}%
{\protect \APACexlab {{\protect \BCnt {1}}}}}]{%
blanco2026benddata}
\APACinsertmetastar {%
blanco2026benddata}%
\begin{APACrefauthors}%
Blanco-Claraco, J\BPBI L.%
\end{APACrefauthors}%
\unskip\
\newblock
\APACrefYearMonthDay{2026{\protect \BCnt {1}}}{{\APACmonth{12}}}{}.
\newblock
\APACrefbtitle {Data for ``{The} Bend Is in the Data: Apparent Beam Elevation
  Offsets in Six Public {LiDAR} Datasets, Estimated from Gravity''.} {Data for
  ``{The} bend is in the data: Apparent beam elevation offsets in six public
  {LiDAR} datasets, estimated from gravity''.}
\newblock
\APAChowpublished {Zenodo}.
\newblock
\APACrefnote{Dataset, version 1.0}
\newblock
\begin{APACrefDOI} \doi{10.5281/zenodo.25377795} \end{APACrefDOI}
\PrintBackRefs{\CurrentBib}

\bibitem [\protect \citeauthoryear {%
Blanco-Claraco%
}{%
Blanco-Claraco%
}{%
{\protect \APACyear {2026}}%
{\protect \APACexlab {{\protect \BCnt {2}}}}}]{%
lidarbagcorrection}
\APACinsertmetastar {%
lidarbagcorrection}%
\begin{APACrefauthors}%
Blanco-Claraco, J\BPBI L.%
\end{APACrefauthors}%
\unskip\
\newblock
\APACrefYearMonthDay{2026{\protect \BCnt {2}}}{{\APACmonth{12}}}{}.
\newblock
\APACrefbtitle {lidar\_bag\_correction: Write copies of {ROS}~1/{ROS}~2
  recordings with the {LiDAR} beam elevations corrected.}
  {lidar\_bag\_correction: Write copies of {ROS}~1/{ROS}~2 recordings with the
  {LiDAR} beam elevations corrected.}
\newblock
\APAChowpublished {\url{https://github.com/MOLAorg/lidar_bag_correction}}.
\newblock
\APACrefnote{Version 1.0.0, first published Dec.~6, 2026}
\PrintBackRefs{\CurrentBib}

\bibitem [\protect \citeauthoryear {%
Blanco-Claraco%
}{%
Blanco-Claraco%
}{%
{\protect \APACyear {2026}}%
{\protect \APACexlab {{\protect \BCnt {3}}}}}]{%
blanco2026molalio}
\APACinsertmetastar {%
blanco2026molalio}%
\begin{APACrefauthors}%
Blanco-Claraco, J\BPBI L.%
\end{APACrefauthors}%
\unskip\
\newblock
\APACrefYearMonthDay{2026{\protect \BCnt {3}}}{}{}.
\newblock
\APACrefbtitle {{MOLA-LIO}: {LiDAR}-inertial odometry by fixed-lag factor-graph
  smoothing and dual-layer local maps.} {{MOLA-LIO}: {LiDAR}-inertial odometry
  by fixed-lag factor-graph smoothing and dual-layer local maps.}
\newblock
\APACrefnote{Manuscript in preparation}
\PrintBackRefs{\CurrentBib}

\bibitem [\protect \citeauthoryear {%
Blanco-Claraco%
}{%
Blanco-Claraco%
}{%
{\protect \APACyear {2026}}%
{\protect \APACexlab {{\protect \BCnt {4}}}}}]{%
blanco2026molaliocode}
\APACinsertmetastar {%
blanco2026molaliocode}%
\begin{APACrefauthors}%
Blanco-Claraco, J\BPBI L.%
\end{APACrefauthors}%
\unskip\
\newblock
\APACrefYearMonthDay{2026{\protect \BCnt {4}}}{}{}.
\newblock
\APACrefbtitle {{MOLA-LIO} source code: the {MOLA} {LiDAR} odometry and state
  estimation modules.} {{MOLA-LIO} source code: the {MOLA} {LiDAR} odometry and
  state estimation modules.}
\newblock
\APAChowpublished {\url{https://github.com/MOLAorg/mola_lidar_odometry},
  \url{https://github.com/MOLAorg/mola_state_estimation}}.
\PrintBackRefs{\CurrentBib}

\bibitem [\protect \citeauthoryear {%
Blanco-Claraco%
}{%
Blanco-Claraco%
}{%
{\protect \APACyear {2026}}%
{\protect \APACexlab {{\protect \BCnt {5}}}}}]{%
blanco2026molawrappers}
\APACinsertmetastar {%
blanco2026molawrappers}%
\begin{APACrefauthors}%
Blanco-Claraco, J\BPBI L.%
\end{APACrefauthors}%
\unskip\
\newblock
\APACrefYearMonthDay{2026{\protect \BCnt {5}}}{}{}.
\newblock
\APACrefbtitle {{MOLA} wrappers of {CIO-LIO}, {DLIO}, {FAST-LIO2} and {GLIM}.}
  {{MOLA} wrappers of {CIO-LIO}, {DLIO}, {FAST-LIO2} and {GLIM}.}
\newblock
\APAChowpublished {\url{https://github.com/MOLAorg/mola_cio_lio_wrapper},
  \url{https://github.com/MOLAorg/mola_dlio_wrapper},
  \url{https://github.com/MOLAorg/mola_fast_lio2_wrapper},
  \url{https://github.com/MOLAorg/mola_glim_wrapper}}.
\PrintBackRefs{\CurrentBib}

\bibitem [\protect \citeauthoryear {%
Boxan%
\ \protect \BOthers {.}}{%
Boxan%
\ \protect \BOthers {.}}{%
{\protect \APACyear {2026}}%
}]{%
boxan2026fomo}
\APACinsertmetastar {%
boxan2026fomo}%
\begin{APACrefauthors}%
Boxan, M.%
, Jeanson, G.%
, Krawciw, A.%
, Daum, E.%
, Qiao, X.%
, Lilge, S.%
\BDBL {}Pomerleau, F.%
\end{APACrefauthors}%
\unskip\
\newblock
\APACrefYearMonthDay{2026}{}{}.
\newblock
{\BBOQ}\APACrefatitle {{FoMo}: A Multi-Season Dataset for Robot Navigation in
  {For{\^e}t Montmorency}} {{FoMo}: A multi-season dataset for robot navigation
  in {For{\^e}t Montmorency}}.{\BBCQ}
\newblock
\APACjournalVolNumPages{The International Journal of Robotics Research}{}{}{}.
\newblock
\APACrefnote{OnlineFirst}
\newblock
\begin{APACrefDOI} \doi{10.1177/02783649261491481} \end{APACrefDOI}
\PrintBackRefs{\CurrentBib}

\bibitem [\protect \citeauthoryear {%
Brizi%
\ \protect \BOthers {.}}{%
Brizi%
\ \protect \BOthers {.}}{%
{\protect \APACyear {2024}}%
}]{%
brizi2024vbr}
\APACinsertmetastar {%
brizi2024vbr}%
\begin{APACrefauthors}%
Brizi, L.%
, Giacomini, E.%
, Di~Giammarino, L.%
, Ferrari, S.%
, Salem, O.%
, De~Rebotti, L.%
\BCBL {}\ \BBA {} Grisetti, G.%
\end{APACrefauthors}%
\unskip\
\newblock
\APACrefYearMonthDay{2024}{}{}.
\newblock
{\BBOQ}\APACrefatitle {{VBR}: A Vision Benchmark in {Rome}} {{VBR}: A vision
  benchmark in {Rome}}.{\BBCQ}
\newblock
\BIn{} \APACrefbtitle {{IEEE International Conference on Robotics and
  Automation (ICRA)}} {{IEEE International Conference on Robotics and
  Automation (ICRA)}}\ (\BPGS\ 15868--15874).
\newblock
\begin{APACrefDOI} \doi{10.1109/ICRA57147.2024.10611395} \end{APACrefDOI}
\PrintBackRefs{\CurrentBib}

\bibitem [\protect \citeauthoryear {%
K.~Chen%
, Nemiroff%
\BCBL {}\ \BBA {} Lopez%
}{%
K.~Chen%
\ \protect \BOthers {.}}{%
{\protect \APACyear {2023}}%
}]{%
chen2023dlio}
\APACinsertmetastar {%
chen2023dlio}%
\begin{APACrefauthors}%
Chen, K.%
, Nemiroff, R.%
\BCBL {}\ \BBA {} Lopez, B\BPBI T.%
\end{APACrefauthors}%
\unskip\
\newblock
\APACrefYearMonthDay{2023}{}{}.
\newblock
{\BBOQ}\APACrefatitle {Direct {LiDAR}-Inertial Odometry: Lightweight {LIO} with
  Continuous-Time Motion Correction} {Direct {LiDAR}-inertial odometry:
  Lightweight {LIO} with continuous-time motion correction}.{\BBCQ}
\newblock
\BIn{} \APACrefbtitle {{IEEE International Conference on Robotics and
  Automation (ICRA)}} {{IEEE International Conference on Robotics and
  Automation (ICRA)}}\ (\BPGS\ 3983--3989).
\newblock
\begin{APACrefDOI} \doi{10.1109/ICRA48891.2023.10160508} \end{APACrefDOI}
\PrintBackRefs{\CurrentBib}

\bibitem [\protect \citeauthoryear {%
Z.~Chen%
\ \protect \BOthers {.}}{%
Z.~Chen%
\ \protect \BOthers {.}}{%
{\protect \APACyear {2026}}%
}]{%
chen2025geode}
\APACinsertmetastar {%
chen2025geode}%
\begin{APACrefauthors}%
Chen, Z.%
, Qi, Y.%
, Feng, D.%
, Zhuang, X.%
, Chen, H.%
, Hu, X.%
\BDBL {}Lu, P.%
\end{APACrefauthors}%
\unskip\
\newblock
\APACrefYearMonthDay{2026}{}{}.
\newblock
{\BBOQ}\APACrefatitle {Heterogeneous {LiDAR} Dataset for Benchmarking Robust
  Localization in Diverse Degenerate Scenarios} {Heterogeneous {LiDAR} dataset
  for benchmarking robust localization in diverse degenerate scenarios}.{\BBCQ}
\newblock
\APACjournalVolNumPages{The International Journal of Robotics
  Research}{45}{1}{6--22}.
\newblock
\begin{APACrefDOI} \doi{10.1177/02783649251344967} \end{APACrefDOI}
\PrintBackRefs{\CurrentBib}

\bibitem [\protect \citeauthoryear {%
Cioni%
}{%
Cioni%
}{%
{\protect \APACyear {2026}}%
}]{%
ciolio2026}
\APACinsertmetastar {%
ciolio2026}%
\begin{APACrefauthors}%
Cioni, J.%
\end{APACrefauthors}%
\unskip\
\newblock
\APACrefYearMonthDay{2026}{}{}.
\newblock
\APACrefbtitle {{CIO-LIO}: Covariance Informed Optimization {LiDAR}-Inertial
  Odometry.} {{CIO-LIO}: Covariance informed optimization {LiDAR}-inertial
  odometry.}
\newblock
\APAChowpublished {\url{https://github.com/Cionix90/cio_lio}}.
\newblock
\APACrefnote{Software; derived from {RKO-LIO}}
\PrintBackRefs{\CurrentBib}

\bibitem [\protect \citeauthoryear {%
Daum%
, De~Martini%
, Dune%
\BCBL {}\ \BBA {} Pomerleau%
}{%
Daum%
\ \protect \BOthers {.}}{%
{\protect \APACyear {2026}}%
}]{%
daum2026curvature}
\APACinsertmetastar {%
daum2026curvature}%
\begin{APACrefauthors}%
Daum, E.%
, De~Martini, D.%
, Dune, C.%
\BCBL {}\ \BBA {} Pomerleau, F.%
\end{APACrefauthors}%
\unskip\
\newblock
\APACrefYearMonthDay{2026}{}{}.
\newblock
\APACrefbtitle {Comparing Trajectories from Positions Alone: Curvature-Based
  Time Alignment and Drift Error Metric.} {Comparing trajectories from
  positions alone: Curvature-based time alignment and drift error metric.}
\newblock
\APAChowpublished {arXiv:2609.14936}.
\PrintBackRefs{\CurrentBib}

\bibitem [\protect \citeauthoryear {%
Dellenbach%
, Deschaud%
, Jacquet%
\BCBL {}\ \BBA {} Goulette%
}{%
Dellenbach%
\ \protect \BOthers {.}}{%
{\protect \APACyear {2022}}%
}]{%
dellenbach2022ct}
\APACinsertmetastar {%
dellenbach2022ct}%
\begin{APACrefauthors}%
Dellenbach, P.%
, Deschaud, J\BHBI E.%
, Jacquet, B.%
\BCBL {}\ \BBA {} Goulette, F.%
\end{APACrefauthors}%
\unskip\
\newblock
\APACrefYearMonthDay{2022}{}{}.
\newblock
{\BBOQ}\APACrefatitle {{CT-ICP: Real-time elastic LiDAR odometry with loop
  closure}} {{CT-ICP: Real-time elastic LiDAR odometry with loop
  closure}}.{\BBCQ}
\newblock
\BIn{} \APACrefbtitle {{2022 International Conference on Robotics and
  Automation (ICRA)}} {{2022 International Conference on Robotics and
  Automation (ICRA)}}\ (\BPGS\ 5580--5586).
\PrintBackRefs{\CurrentBib}

\bibitem [\protect \citeauthoryear {%
Deschaud%
}{%
Deschaud%
}{%
{\protect \APACyear {2018}}%
}]{%
deschaud2018imls}
\APACinsertmetastar {%
deschaud2018imls}%
\begin{APACrefauthors}%
Deschaud, J\BHBI E.%
\end{APACrefauthors}%
\unskip\
\newblock
\APACrefYearMonthDay{2018}{}{}.
\newblock
{\BBOQ}\APACrefatitle {{IMLS-SLAM}: Scan-to-model matching based on {3D} data}
  {{IMLS-SLAM}: Scan-to-model matching based on {3D} data}.{\BBCQ}
\newblock
\BIn{} \APACrefbtitle {{2018 IEEE International Conference on Robotics and
  Automation (ICRA)}} {{2018 IEEE International Conference on Robotics and
  Automation (ICRA)}}\ (\BPGS\ 2480--2485).
\PrintBackRefs{\CurrentBib}

\bibitem [\protect \citeauthoryear {%
Geiger%
, Lenz%
\BCBL {}\ \BBA {} Urtasun%
}{%
Geiger%
\ \protect \BOthers {.}}{%
{\protect \APACyear {2012}}%
}]{%
geiger2012kitti}
\APACinsertmetastar {%
geiger2012kitti}%
\begin{APACrefauthors}%
Geiger, A.%
, Lenz, P.%
\BCBL {}\ \BBA {} Urtasun, R.%
\end{APACrefauthors}%
\unskip\
\newblock
\APACrefYearMonthDay{2012}{}{}.
\newblock
{\BBOQ}\APACrefatitle {Are We Ready for Autonomous Driving? {The KITTI} Vision
  Benchmark Suite} {Are we ready for autonomous driving? {The KITTI} vision
  benchmark suite}.{\BBCQ}
\newblock
\BIn{} \APACrefbtitle {{IEEE Conference on Computer Vision and Pattern
  Recognition (CVPR)}} {{IEEE Conference on Computer Vision and Pattern
  Recognition (CVPR)}}\ (\BPGS\ 3354--3361).
\newblock
\begin{APACrefDOI} \doi{10.1109/CVPR.2012.6248074} \end{APACrefDOI}
\PrintBackRefs{\CurrentBib}

\bibitem [\protect \citeauthoryear {%
C.~Glennie%
\ \BBA {} Lichti%
}{%
C.~Glennie%
\ \BBA {} Lichti%
}{%
{\protect \APACyear {2010}}%
}]{%
glennie2010hdl64}
\APACinsertmetastar {%
glennie2010hdl64}%
\begin{APACrefauthors}%
Glennie, C.%
\BCBT {}\ \BBA {} Lichti, D\BPBI D.%
\end{APACrefauthors}%
\unskip\
\newblock
\APACrefYearMonthDay{2010}{}{}.
\newblock
{\BBOQ}\APACrefatitle {Static Calibration and Analysis of the {Velodyne HDL-64E
  S2} for High Accuracy Mobile Scanning} {Static calibration and analysis of
  the {Velodyne HDL-64E S2} for high accuracy mobile scanning}.{\BBCQ}
\newblock
\APACjournalVolNumPages{Remote Sensing}{2}{6}{1610--1624}.
\newblock
\begin{APACrefDOI} \doi{10.3390/rs2061610} \end{APACrefDOI}
\PrintBackRefs{\CurrentBib}

\bibitem [\protect \citeauthoryear {%
C\BPBI L.~Glennie%
, Kusari%
\BCBL {}\ \BBA {} Facchin%
}{%
C\BPBI L.~Glennie%
\ \protect \BOthers {.}}{%
{\protect \APACyear {2016}}%
}]{%
glennie2016vlp16}
\APACinsertmetastar {%
glennie2016vlp16}%
\begin{APACrefauthors}%
Glennie, C\BPBI L.%
, Kusari, A.%
\BCBL {}\ \BBA {} Facchin, A.%
\end{APACrefauthors}%
\unskip\
\newblock
\APACrefYearMonthDay{2016}{}{}.
\newblock
{\BBOQ}\APACrefatitle {Calibration and Stability Analysis of the {VLP-16} Laser
  Scanner} {Calibration and stability analysis of the {VLP-16} laser
  scanner}.{\BBCQ}
\newblock
\APACjournalVolNumPages{Int. Arch. Photogramm. Remote Sens. Spatial Inf.
  Sci.}{XL-3/W4}{}{55--60}.
\newblock
\begin{APACrefDOI} \doi{10.5194/isprs-archives-XL-3-W4-55-2016}
  \end{APACrefDOI}
\PrintBackRefs{\CurrentBib}

\bibitem [\protect \citeauthoryear {%
Koide%
, Yokozuka%
, Oishi%
\BCBL {}\ \BBA {} Banno%
}{%
Koide%
\ \protect \BOthers {.}}{%
{\protect \APACyear {2024}}%
}]{%
koide2024glim}
\APACinsertmetastar {%
koide2024glim}%
\begin{APACrefauthors}%
Koide, K.%
, Yokozuka, M.%
, Oishi, S.%
\BCBL {}\ \BBA {} Banno, A.%
\end{APACrefauthors}%
\unskip\
\newblock
\APACrefYearMonthDay{2024}{}{}.
\newblock
{\BBOQ}\APACrefatitle {{GLIM}: {3D} Range-Inertial Localization and Mapping
  with {GPU}-Accelerated Scan Matching Factors} {{GLIM}: {3D} range-inertial
  localization and mapping with {GPU}-accelerated scan matching
  factors}.{\BBCQ}
\newblock
\APACjournalVolNumPages{Robotics and Autonomous Systems}{179}{}{104750}.
\newblock
\begin{APACrefDOI} \doi{10.1016/j.robot.2024.104750} \end{APACrefDOI}
\PrintBackRefs{\CurrentBib}

\bibitem [\protect \citeauthoryear {%
Kurda%
, Steuernagel%
, Jung%
\BCBL {}\ \BBA {} Baum%
}{%
Kurda%
\ \protect \BOthers {.}}{%
{\protect \APACyear {2026}}%
}]{%
kurda2026odyssey}
\APACinsertmetastar {%
kurda2026odyssey}%
\begin{APACrefauthors}%
Kurda, A.%
, Steuernagel, S.%
, Jung, L.%
\BCBL {}\ \BBA {} Baum, M.%
\end{APACrefauthors}%
\unskip\
\newblock
\APACrefYearMonthDay{2026}{}{}.
\newblock
{\BBOQ}\APACrefatitle {{Odyssey}: An Automotive Lidar-Inertial Odometry Dataset
  with {GNSS}-Denied Situations} {{Odyssey}: An automotive lidar-inertial
  odometry dataset with {GNSS}-denied situations}.{\BBCQ}
\newblock
\APACjournalVolNumPages{The International Journal of Robotics Research}{}{}{}.
\newblock
\begin{APACrefDOI} \doi{10.1177/02783649261495584} \end{APACrefDOI}
\PrintBackRefs{\CurrentBib}

\bibitem [\protect \citeauthoryear {%
Levinson%
\ \BBA {} Thrun%
}{%
Levinson%
\ \BBA {} Thrun%
}{%
{\protect \APACyear {2014}}%
}]{%
levinson2014unsupervised}
\APACinsertmetastar {%
levinson2014unsupervised}%
\begin{APACrefauthors}%
Levinson, J.%
\BCBT {}\ \BBA {} Thrun, S.%
\end{APACrefauthors}%
\unskip\
\newblock
\APACrefYearMonthDay{2014}{}{}.
\newblock
{\BBOQ}\APACrefatitle {Unsupervised Calibration for Multi-beam Lasers}
  {Unsupervised calibration for multi-beam lasers}.{\BBCQ}
\newblock
\BIn{} \APACrefbtitle {{Experimental Robotics: The 12th International Symposium
  on Experimental Robotics}} {{Experimental Robotics: The 12th International
  Symposium on Experimental Robotics}}\ (\BVOL~79, \BPGS\ 179--193).
\newblock
\APACaddressPublisher{}{Springer}.
\newblock
\begin{APACrefDOI} \doi{10.1007/978-3-642-28572-1_13} \end{APACrefDOI}
\PrintBackRefs{\CurrentBib}

\bibitem [\protect \citeauthoryear {%
Li%
, Yu%
, Pe{\~n}a~Queralta%
\BCBL {}\ \BBA {} Westerlund%
}{%
Li%
\ \protect \BOthers {.}}{%
{\protect \APACyear {2022}}%
}]{%
li2022tiers}
\APACinsertmetastar {%
li2022tiers}%
\begin{APACrefauthors}%
Li, Q.%
, Yu, X.%
, Pe{\~n}a~Queralta, J.%
\BCBL {}\ \BBA {} Westerlund, T.%
\end{APACrefauthors}%
\unskip\
\newblock
\APACrefYearMonthDay{2022}{}{}.
\newblock
{\BBOQ}\APACrefatitle {Multi-Modal Lidar Dataset for Benchmarking
  General-Purpose Localization and Mapping Algorithms} {Multi-modal lidar
  dataset for benchmarking general-purpose localization and mapping
  algorithms}.{\BBCQ}
\newblock
\BIn{} \APACrefbtitle {{IEEE/RSJ International Conference on Intelligent Robots
  and Systems (IROS)}} {{IEEE/RSJ International Conference on Intelligent
  Robots and Systems (IROS)}}\ (\BPGS\ 3837--3844).
\newblock
\begin{APACrefDOI} \doi{10.1109/IROS47612.2022.9981078} \end{APACrefDOI}
\PrintBackRefs{\CurrentBib}

\bibitem [\protect \citeauthoryear {%
Liu%
\ \protect \BOthers {.}}{%
Liu%
\ \protect \BOthers {.}}{%
{\protect \APACyear {2024}}%
}]{%
liu2024botanic}
\APACinsertmetastar {%
liu2024botanic}%
\begin{APACrefauthors}%
Liu, Y.%
, Fu, Y.%
, Qin, M.%
, Xu, Y.%
, Xu, B.%
, Chen, F.%
\BDBL {}Zhao, H.%
\end{APACrefauthors}%
\unskip\
\newblock
\APACrefYearMonthDay{2024}{}{}.
\newblock
{\BBOQ}\APACrefatitle {{BotanicGarden}: A High-Quality Dataset for Robot
  Navigation in Unstructured Natural Environments} {{BotanicGarden}: A
  high-quality dataset for robot navigation in unstructured natural
  environments}.{\BBCQ}
\newblock
\APACjournalVolNumPages{IEEE Robotics and Automation
  Letters}{9}{3}{2798--2805}.
\newblock
\begin{APACrefDOI} \doi{10.1109/LRA.2024.3359548} \end{APACrefDOI}
\PrintBackRefs{\CurrentBib}

\bibitem [\protect \citeauthoryear {%
Lv%
\ \protect \BOthers {.}}{%
Lv%
\ \protect \BOthers {.}}{%
{\protect \APACyear {2022}}%
}]{%
lv2022oalicalib}
\APACinsertmetastar {%
lv2022oalicalib}%
\begin{APACrefauthors}%
Lv, J.%
, Zuo, X.%
, Hu, K.%
, Xu, J.%
, Huang, G.%
\BCBL {}\ \BBA {} Liu, Y.%
\end{APACrefauthors}%
\unskip\
\newblock
\APACrefYearMonthDay{2022}{}{}.
\newblock
{\BBOQ}\APACrefatitle {Observability-Aware Intrinsic and Extrinsic Calibration
  of {LiDAR-IMU} Systems} {Observability-aware intrinsic and extrinsic
  calibration of {LiDAR-IMU} systems}.{\BBCQ}
\newblock
\APACjournalVolNumPages{IEEE Transactions on Robotics}{38}{6}{3734--3753}.
\newblock
\begin{APACrefDOI} \doi{10.1109/TRO.2022.3174476} \end{APACrefDOI}
\PrintBackRefs{\CurrentBib}

\bibitem [\protect \citeauthoryear {%
Malladi%
, Guadagnino%
, Lobefaro%
\BCBL {}\ \BBA {} Stachniss%
}{%
Malladi%
\ \protect \BOthers {.}}{%
{\protect \APACyear {2026}}%
}]{%
malladi2026rkolio}
\APACinsertmetastar {%
malladi2026rkolio}%
\begin{APACrefauthors}%
Malladi, M\BPBI V\BPBI R.%
, Guadagnino, T.%
, Lobefaro, L.%
\BCBL {}\ \BBA {} Stachniss, C.%
\end{APACrefauthors}%
\unskip\
\newblock
\APACrefYearMonthDay{2026}{}{}.
\newblock
{\BBOQ}\APACrefatitle {Robust Approach for {LiDAR}-Inertial Odometry Without
  Sensor-Specific Modeling} {Robust approach for {LiDAR}-inertial odometry
  without sensor-specific modeling}.{\BBCQ}
\newblock
\APACjournalVolNumPages{IEEE Robotics and Automation
  Letters}{11}{6}{7420--7427}.
\newblock
\begin{APACrefDOI} \doi{10.1109/LRA.2026.3685966} \end{APACrefDOI}
\PrintBackRefs{\CurrentBib}

\bibitem [\protect \citeauthoryear {%
Muhammad%
\ \BBA {} Lacroix%
}{%
Muhammad%
\ \BBA {} Lacroix%
}{%
{\protect \APACyear {2010}}%
}]{%
muhammad2010calibration}
\APACinsertmetastar {%
muhammad2010calibration}%
\begin{APACrefauthors}%
Muhammad, N.%
\BCBT {}\ \BBA {} Lacroix, S.%
\end{APACrefauthors}%
\unskip\
\newblock
\APACrefYearMonthDay{2010}{}{}.
\newblock
{\BBOQ}\APACrefatitle {Calibration of a Rotating Multi-Beam Lidar} {Calibration
  of a rotating multi-beam lidar}.{\BBCQ}
\newblock
\BIn{} \APACrefbtitle {{Proc. IEEE/RSJ Int. Conf. on Intelligent Robots and
  Systems (IROS)}.} {{Proc. IEEE/RSJ Int. Conf. on Intelligent Robots and
  Systems (IROS)}.}
\PrintBackRefs{\CurrentBib}

\bibitem [\protect \citeauthoryear {%
Nguyen%
\ \protect \BOthers {.}}{%
Nguyen%
\ \protect \BOthers {.}}{%
{\protect \APACyear {2022}}%
}]{%
nguyen2022ntuviral}
\APACinsertmetastar {%
nguyen2022ntuviral}%
\begin{APACrefauthors}%
Nguyen, T\BHBI M.%
, Yuan, S.%
, Cao, M.%
, Lyu, Y.%
, Nguyen, T\BPBI H.%
\BCBL {}\ \BBA {} Xie, L.%
\end{APACrefauthors}%
\unskip\
\newblock
\APACrefYearMonthDay{2022}{}{}.
\newblock
{\BBOQ}\APACrefatitle {{NTU VIRAL}: A Visual-Inertial-Ranging-Lidar Dataset,
  from an Aerial Vehicle Viewpoint} {{NTU VIRAL}: A
  visual-inertial-ranging-lidar dataset, from an aerial vehicle
  viewpoint}.{\BBCQ}
\newblock
\APACjournalVolNumPages{The International Journal of Robotics
  Research}{41}{3}{270--280}.
\newblock
\begin{APACrefDOI} \doi{10.1177/02783649211052312} \end{APACrefDOI}
\PrintBackRefs{\CurrentBib}

\bibitem [\protect \citeauthoryear {%
Nguyen%
\ \protect \BOthers {.}}{%
Nguyen%
\ \protect \BOthers {.}}{%
{\protect \APACyear {2024}}%
}]{%
nguyen2024mcd}
\APACinsertmetastar {%
nguyen2024mcd}%
\begin{APACrefauthors}%
Nguyen, T\BHBI M.%
, Yuan, S.%
, Nguyen, T\BPBI H.%
, Yin, P.%
, Cao, H.%
, Xie, L.%
\BDBL {}Blunder, N.%
\end{APACrefauthors}%
\unskip\
\newblock
\APACrefYearMonthDay{2024}{}{}.
\newblock
{\BBOQ}\APACrefatitle {{MCD}: Diverse Large-Scale Multi-Campus Dataset for
  Robot Perception} {{MCD}: Diverse large-scale multi-campus dataset for robot
  perception}.{\BBCQ}
\newblock
\BIn{} \APACrefbtitle {{IEEE/CVF Conference on Computer Vision and Pattern
  Recognition (CVPR)}} {{IEEE/CVF Conference on Computer Vision and Pattern
  Recognition (CVPR)}}\ (\BPGS\ 22304--22313).
\newblock
\begin{APACrefDOI} \doi{10.1109/CVPR52733.2024.02105} \end{APACrefDOI}
\PrintBackRefs{\CurrentBib}

\bibitem [\protect \citeauthoryear {%
Nouira%
, Deschaud%
\BCBL {}\ \BBA {} Goulette%
}{%
Nouira%
\ \protect \BOthers {.}}{%
{\protect \APACyear {2016}}%
}]{%
nouira2016pointcloud}
\APACinsertmetastar {%
nouira2016pointcloud}%
\begin{APACrefauthors}%
Nouira, H.%
, Deschaud, J\BHBI E.%
\BCBL {}\ \BBA {} Goulette, F.%
\end{APACrefauthors}%
\unskip\
\newblock
\APACrefYearMonthDay{2016}{}{}.
\newblock
{\BBOQ}\APACrefatitle {Point Cloud Refinement with a Target-Free Intrinsic
  Calibration of a Mobile Multi-Beam {LIDAR} System} {Point cloud refinement
  with a target-free intrinsic calibration of a mobile multi-beam {LIDAR}
  system}.{\BBCQ}
\newblock
\APACjournalVolNumPages{Int. Arch. Photogramm. Remote Sens. Spatial Inf.
  Sci.}{XLI-B3}{}{359--366}.
\newblock
\begin{APACrefDOI} \doi{10.5194/isprs-archives-XLI-B3-359-2016}
  \end{APACrefDOI}
\PrintBackRefs{\CurrentBib}

\bibitem [\protect \citeauthoryear {%
Ramezani%
\ \protect \BOthers {.}}{%
Ramezani%
\ \protect \BOthers {.}}{%
{\protect \APACyear {2020}}%
}]{%
ramezani2020newer}
\APACinsertmetastar {%
ramezani2020newer}%
\begin{APACrefauthors}%
Ramezani, M.%
, Wang, Y.%
, Camurri, M.%
, Wisth, D.%
, Mattamala, M.%
\BCBL {}\ \BBA {} Fallon, M.%
\end{APACrefauthors}%
\unskip\
\newblock
\APACrefYearMonthDay{2020}{}{}.
\newblock
{\BBOQ}\APACrefatitle {The {Newer College} Dataset: Handheld {LiDAR}, Inertial
  and Vision with Ground Truth} {The {Newer College} dataset: Handheld {LiDAR},
  inertial and vision with ground truth}.{\BBCQ}
\newblock
\BIn{} \APACrefbtitle {{IEEE/RSJ International Conference on Intelligent Robots
  and Systems (IROS)}} {{IEEE/RSJ International Conference on Intelligent
  Robots and Systems (IROS)}}\ (\BPGS\ 4353--4360).
\newblock
\APACaddressPublisher{Las Vegas, NV, USA}{}.
\newblock
\begin{APACrefDOI} \doi{10.1109/IROS45743.2020.9340849} \end{APACrefDOI}
\PrintBackRefs{\CurrentBib}

\bibitem [\protect \citeauthoryear {%
R{\o}nning%
, Saqib%
\BCBL {}\ \BBA {} W{\k{a}}sowski%
}{%
R{\o}nning%
\ \protect \BOthers {.}}{%
{\protect \APACyear {2026}}%
}]{%
ronning2026scoring}
\APACinsertmetastar {%
ronning2026scoring}%
\begin{APACrefauthors}%
R{\o}nning, O.%
, Saqib, U.%
\BCBL {}\ \BBA {} W{\k{a}}sowski, A.%
\end{APACrefauthors}%
\unskip\
\newblock
\APACrefYearMonthDay{2026}{}{}.
\newblock
\APACrefbtitle {You Should Be Properly Scoring Your Odometry.} {You should be
  properly scoring your odometry.}
\newblock
\APAChowpublished {arXiv:2609.25900}.
\PrintBackRefs{\CurrentBib}

\bibitem [\protect \citeauthoryear {%
Shan%
\ \BBA {} Englot%
}{%
Shan%
\ \BBA {} Englot%
}{%
{\protect \APACyear {2018}}%
}]{%
shan2018lego}
\APACinsertmetastar {%
shan2018lego}%
\begin{APACrefauthors}%
Shan, T.%
\BCBT {}\ \BBA {} Englot, B.%
\end{APACrefauthors}%
\unskip\
\newblock
\APACrefYearMonthDay{2018}{}{}.
\newblock
{\BBOQ}\APACrefatitle {{LeGO-LOAM}: Lightweight and Ground-Optimized Lidar
  Odometry and Mapping on Variable Terrain} {{LeGO-LOAM}: Lightweight and
  ground-optimized lidar odometry and mapping on variable terrain}.{\BBCQ}
\newblock
\BIn{} \APACrefbtitle {{IEEE/RSJ International Conference on Intelligent Robots
  and Systems (IROS)}} {{IEEE/RSJ International Conference on Intelligent
  Robots and Systems (IROS)}}\ (\BPGS\ 4758--4765).
\newblock
\begin{APACrefDOI} \doi{10.1109/IROS.2018.8594299} \end{APACrefDOI}
\PrintBackRefs{\CurrentBib}

\bibitem [\protect \citeauthoryear {%
Sheehan%
, Harrison%
\BCBL {}\ \BBA {} Newman%
}{%
Sheehan%
\ \protect \BOthers {.}}{%
{\protect \APACyear {2012}}%
}]{%
sheehan2012selfcalib}
\APACinsertmetastar {%
sheehan2012selfcalib}%
\begin{APACrefauthors}%
Sheehan, M.%
, Harrison, A.%
\BCBL {}\ \BBA {} Newman, P.%
\end{APACrefauthors}%
\unskip\
\newblock
\APACrefYearMonthDay{2012}{}{}.
\newblock
{\BBOQ}\APACrefatitle {Self-calibration for a {3D} laser} {Self-calibration for
  a {3D} laser}.{\BBCQ}
\newblock
\APACjournalVolNumPages{The International Journal of Robotics
  Research}{31}{5}{675--687}.
\PrintBackRefs{\CurrentBib}

\bibitem [\protect \citeauthoryear {%
Soudarissanane%
, Lindenbergh%
, Menenti%
\BCBL {}\ \BBA {} Teunissen%
}{%
Soudarissanane%
\ \protect \BOthers {.}}{%
{\protect \APACyear {2011}}%
}]{%
soudarissanane2011scanning}
\APACinsertmetastar {%
soudarissanane2011scanning}%
\begin{APACrefauthors}%
Soudarissanane, S.%
, Lindenbergh, R.%
, Menenti, M.%
\BCBL {}\ \BBA {} Teunissen, P.%
\end{APACrefauthors}%
\unskip\
\newblock
\APACrefYearMonthDay{2011}{}{}.
\newblock
{\BBOQ}\APACrefatitle {Scanning geometry: Influencing factor on the quality of
  terrestrial laser scanning points} {Scanning geometry: Influencing factor on
  the quality of terrestrial laser scanning points}.{\BBCQ}
\newblock
\APACjournalVolNumPages{ISPRS Journal of Photogrammetry and Remote
  Sensing}{66}{4}{389--399}.
\newblock
\begin{APACrefDOI} \doi{10.1016/j.isprsjprs.2011.01.005} \end{APACrefDOI}
\PrintBackRefs{\CurrentBib}

\bibitem [\protect \citeauthoryear {%
Sturm%
, Engelhard%
, Endres%
, Burgard%
\BCBL {}\ \BBA {} Cremers%
}{%
Sturm%
\ \protect \BOthers {.}}{%
{\protect \APACyear {2012}}%
}]{%
sturm2012tum}
\APACinsertmetastar {%
sturm2012tum}%
\begin{APACrefauthors}%
Sturm, J.%
, Engelhard, N.%
, Endres, F.%
, Burgard, W.%
\BCBL {}\ \BBA {} Cremers, D.%
\end{APACrefauthors}%
\unskip\
\newblock
\APACrefYearMonthDay{2012}{}{}.
\newblock
{\BBOQ}\APACrefatitle {A Benchmark for the Evaluation of {RGB-D} {SLAM}
  Systems} {A benchmark for the evaluation of {RGB-D} {SLAM} systems}.{\BBCQ}
\newblock
\BIn{} \APACrefbtitle {{IEEE/RSJ International Conference on Intelligent Robots
  and Systems (IROS)}} {{IEEE/RSJ International Conference on Intelligent
  Robots and Systems (IROS)}}\ (\BPGS\ 573--580).
\newblock
\begin{APACrefDOI} \doi{10.1109/IROS.2012.6385773} \end{APACrefDOI}
\PrintBackRefs{\CurrentBib}

\bibitem [\protect \citeauthoryear {%
Tao%
\ \protect \BOthers {.}}{%
Tao%
\ \protect \BOthers {.}}{%
{\protect \APACyear {2026}}%
}]{%
tao2025spires}
\APACinsertmetastar {%
tao2025spires}%
\begin{APACrefauthors}%
Tao, Y.%
, Mu{\~n}oz-Ba{\~n}{\'o}n, M\BPBI {\'A}.%
, Zhang, L.%
, Wang, J.%
, Fu, L\BPBI F\BPBI T.%
\BCBL {}\ \BBA {} Fallon, M.%
\end{APACrefauthors}%
\unskip\
\newblock
\APACrefYearMonthDay{2026}{}{}.
\newblock
{\BBOQ}\APACrefatitle {The {Oxford Spires} Dataset: Benchmarking Large-Scale
  {LiDAR}-Visual Localisation, Reconstruction and Radiance Field Methods} {The
  {Oxford Spires} dataset: Benchmarking large-scale {LiDAR}-visual
  localisation, reconstruction and radiance field methods}.{\BBCQ}
\newblock
\APACjournalVolNumPages{The International Journal of Robotics
  Research}{45}{6}{839--857}.
\newblock
\begin{APACrefDOI} \doi{10.1177/02783649251369905} \end{APACrefDOI}
\PrintBackRefs{\CurrentBib}

\bibitem [\protect \citeauthoryear {%
Tuna%
\ \protect \BOthers {.}}{%
Tuna%
\ \protect \BOthers {.}}{%
{\protect \APACyear {2026}}%
}]{%
tuna2026grandtour}
\APACinsertmetastar {%
tuna2026grandtour}%
\begin{APACrefauthors}%
Tuna, T.%
, Frey, J.%
, Fu, L\BPBI F\BPBI T.%
, Patterson, K.%
, Xu, T.%
, Fallon, M.%
\BDBL {}Hutter, M.%
\end{APACrefauthors}%
\unskip\
\newblock
\APACrefYearMonthDay{2026}{}{}.
\newblock
{\BBOQ}\APACrefatitle {{GrandTour}: A Legged Robotics Dataset in the Wild for
  Multi-Modal Perception and State Estimation} {{GrandTour}: A legged robotics
  dataset in the wild for multi-modal perception and state estimation}.{\BBCQ}
\newblock
\APACjournalVolNumPages{The International Journal of Robotics Research}{}{}{}.
\newblock
\APACrefnote{OnlineFirst}
\newblock
\begin{APACrefDOI} \doi{10.1177/02783649261480737} \end{APACrefDOI}
\PrintBackRefs{\CurrentBib}

\bibitem [\protect \citeauthoryear {%
Umeyama%
}{%
Umeyama%
}{%
{\protect \APACyear {1991}}%
}]{%
umeyama1991}
\APACinsertmetastar {%
umeyama1991}%
\begin{APACrefauthors}%
Umeyama, S.%
\end{APACrefauthors}%
\unskip\
\newblock
\APACrefYearMonthDay{1991}{}{}.
\newblock
{\BBOQ}\APACrefatitle {Least-Squares Estimation of Transformation Parameters
  Between Two Point Patterns} {Least-squares estimation of transformation
  parameters between two point patterns}.{\BBCQ}
\newblock
\APACjournalVolNumPages{IEEE Transactions on Pattern Analysis and Machine
  Intelligence}{13}{4}{376--380}.
\newblock
\begin{APACrefDOI} \doi{10.1109/34.88573} \end{APACrefDOI}
\PrintBackRefs{\CurrentBib}

\bibitem [\protect \citeauthoryear {%
Vizzo%
\ \protect \BOthers {.}}{%
Vizzo%
\ \protect \BOthers {.}}{%
{\protect \APACyear {2023}}%
}]{%
vizzo2023kissicp}
\APACinsertmetastar {%
vizzo2023kissicp}%
\begin{APACrefauthors}%
Vizzo, I.%
, Guadagnino, T.%
, Mersch, B.%
, Wiesmann, L.%
, Behley, J.%
\BCBL {}\ \BBA {} Stachniss, C.%
\end{APACrefauthors}%
\unskip\
\newblock
\APACrefYearMonthDay{2023}{}{}.
\newblock
{\BBOQ}\APACrefatitle {{KISS-ICP}: In Defense of Point-to-Point {ICP} --
  Simple, Accurate, and Robust Registration If Done the Right Way} {{KISS-ICP}:
  In defense of point-to-point {ICP} -- simple, accurate, and robust
  registration if done the right way}.{\BBCQ}
\newblock
\APACjournalVolNumPages{IEEE Robotics and Automation
  Letters}{8}{2}{1029--1036}.
\newblock
\begin{APACrefDOI} \doi{10.1109/LRA.2023.3236571} \end{APACrefDOI}
\PrintBackRefs{\CurrentBib}

\bibitem [\protect \citeauthoryear {%
Xu%
, Cai%
, He%
, Lin%
\BCBL {}\ \BBA {} Zhang%
}{%
Xu%
\ \protect \BOthers {.}}{%
{\protect \APACyear {2022}}%
}]{%
xu2022fastlio2}
\APACinsertmetastar {%
xu2022fastlio2}%
\begin{APACrefauthors}%
Xu, W.%
, Cai, Y.%
, He, D.%
, Lin, J.%
\BCBL {}\ \BBA {} Zhang, F.%
\end{APACrefauthors}%
\unskip\
\newblock
\APACrefYearMonthDay{2022}{}{}.
\newblock
{\BBOQ}\APACrefatitle {{FAST-LIO2}: Fast Direct {LiDAR}-Inertial Odometry}
  {{FAST-LIO2}: Fast direct {LiDAR}-inertial odometry}.{\BBCQ}
\newblock
\APACjournalVolNumPages{IEEE Transactions on Robotics}{38}{4}{2053--2073}.
\newblock
\begin{APACrefDOI} \doi{10.1109/TRO.2022.3141876} \end{APACrefDOI}
\PrintBackRefs{\CurrentBib}

\bibitem [\protect \citeauthoryear {%
L.~Zhang%
, Camurri%
, Wisth%
\BCBL {}\ \BBA {} Fallon%
}{%
L.~Zhang%
\ \protect \BOthers {.}}{%
{\protect \APACyear {2021}}%
}]{%
zhang2021multi}
\APACinsertmetastar {%
zhang2021multi}%
\begin{APACrefauthors}%
Zhang, L.%
, Camurri, M.%
, Wisth, D.%
\BCBL {}\ \BBA {} Fallon, M.%
\end{APACrefauthors}%
\unskip\
\newblock
\APACrefYearMonthDay{2021}{}{}.
\newblock
{\BBOQ}\APACrefatitle {Multi-camera lidar inertial extension to the {Newer
  College} dataset} {Multi-camera lidar inertial extension to the {Newer
  College} dataset}.{\BBCQ}
\newblock
\APACjournalVolNumPages{arXiv preprint arXiv:2112.08854}{}{}{}.
\PrintBackRefs{\CurrentBib}

\bibitem [\protect \citeauthoryear {%
L.~Zhang%
\ \protect \BOthers {.}}{%
L.~Zhang%
\ \protect \BOthers {.}}{%
{\protect \APACyear {2023}}%
}]{%
zhang2023hiltioxford}
\APACinsertmetastar {%
zhang2023hiltioxford}%
\begin{APACrefauthors}%
Zhang, L.%
, Helmberger, M.%
, Fu, L\BPBI F\BPBI T.%
, Wisth, D.%
, Camurri, M.%
, Scaramuzza, D.%
\BCBL {}\ \BBA {} Fallon, M.%
\end{APACrefauthors}%
\unskip\
\newblock
\APACrefYearMonthDay{2023}{}{}.
\newblock
{\BBOQ}\APACrefatitle {{Hilti-Oxford} Dataset: A Millimeter-Accurate Benchmark
  for Simultaneous Localization and Mapping} {{Hilti-Oxford} dataset: A
  millimeter-accurate benchmark for simultaneous localization and
  mapping}.{\BBCQ}
\newblock
\APACjournalVolNumPages{IEEE Robotics and Automation Letters}{8}{1}{408--415}.
\newblock
\begin{APACrefDOI} \doi{10.1109/LRA.2022.3226077} \end{APACrefDOI}
\PrintBackRefs{\CurrentBib}

\bibitem [\protect \citeauthoryear {%
Z.~Zhang%
\ \BBA {} Scaramuzza%
}{%
Z.~Zhang%
\ \BBA {} Scaramuzza%
}{%
{\protect \APACyear {2018}}%
}]{%
zhang2018tutorial}
\APACinsertmetastar {%
zhang2018tutorial}%
\begin{APACrefauthors}%
Zhang, Z.%
\BCBT {}\ \BBA {} Scaramuzza, D.%
\end{APACrefauthors}%
\unskip\
\newblock
\APACrefYearMonthDay{2018}{}{}.
\newblock
{\BBOQ}\APACrefatitle {A Tutorial on Quantitative Trajectory Evaluation for
  Visual(-Inertial) Odometry} {A tutorial on quantitative trajectory evaluation
  for visual(-inertial) odometry}.{\BBCQ}
\newblock
\BIn{} \APACrefbtitle {{IEEE/RSJ International Conference on Intelligent Robots
  and Systems (IROS)}} {{IEEE/RSJ International Conference on Intelligent
  Robots and Systems (IROS)}}\ (\BPGS\ 7244--7251).
\newblock
\begin{APACrefDOI} \doi{10.1109/IROS.2018.8593941} \end{APACrefDOI}
\PrintBackRefs{\CurrentBib}

\end{thebibliography}

\clearpage
\appendix
\section{Additional analyses and tables}
\label{sect:appendix}

\Cref{tab:other} lists other findings of the calibration audit, \cref{tab:params} the settings
of the methods, \cref{tab:bend} the bend on the published recordings behind \cref{fig:bend},
\cref{tab:kitti_seq} the KITTI results per sequence, \cref{tab:effect} the effect per unit
and method behind \cref{fig:effect}, \cref{tab:lever} the effect of the lever arm of the
accelerometer, \cref{tab:imubias} the effect of a bias of the accelerometer, and \cref{tab:kitti_raw}
the held-out sequences of KITTI's raw recordings.

\begin{table}[!htbp]
\centering
\caption{Other findings of the calibration audit. None changes the bend. The clock offsets were
applied to the scoring of every method alike; the rest was not applied.}
\label{tab:other}
\scriptsize
\setlength{\tabcolsep}{3pt}
\begin{tabular}{@{}p{0.30\columnwidth}p{0.36\columnwidth}p{0.30\columnwidth}@{}}
\toprule
Dataset & Finding & Size \\
\midrule
VBR car & LiDAR-to-IMU rotation$^{a}$ & 0.5 to 1.2\,deg \\
BotanicGarden & rotation, roll and pitch & a few tenths of a deg \\
Oxford Spires & rotation, yaw & a few tenths of a deg \\
GEODE, one rig & rotation, yaw & about 3\,deg \\
Most rigs & LiDAR-to-IMU time lag & a few ms \\
FoMo; VBR car$^{b}$ & LiDAR-to-IMU time lag & 20 to \SI{33}{ms} \\
Two datasets & driver ignores the beam origin & a few hundredths of a deg$^{c}$ \\
VLP-16 rigs & driver skips per-laser vertical offsets & (together) \\
\midrule
\multicolumn{3}{@{}l}{\emph{Clock offset, recording to reference (applied to the scoring)}} \\
Newer College 2020 & sequences 01, 02 (others) & \SI{0.08}{s} ($\le$\SI{0.01}{s}) \\
Newer College 2021 & most (three sequences) & \SI{6}{ms} (46 to \SI{51}{ms}) \\
BotanicGarden & & \SI{0.04}{s} \\
NTU VIRAL & per sequence & $-12$ to $+33$\,ms \\
GEODE & three bridge sequences & 0.20 to \SI{0.35}{s} \\
VBR & car; backpack & \SI{0.025}{s}; \SI{0.05}{s} \\
\midrule
\multicolumn{3}{@{}l}{\emph{Lever arm of the reference (applied to the scoring)}} \\
Newer College & reference to IMU & both years \\
GrandTour & total-station prism & \SI{0.64}{m} \\
\bottomrule
\end{tabular}\\[2pt]
\raggedright\scriptsize $^{a}$Applying it rotated the trajectories by 0.7 to 0.8\,deg, moved $K$ by
at most 0.03\,deg per \SI{100}{m}, and changed the errors little and in no common direction.
$^{b}$One sequence. $^{c}$Of the corrections of \cref{tab:nulls}. Rotations and lags come from one
to four sequences each.
\end{table}

\begin{table}[!htbp]
\centering
\caption{Settings of the methods. Each runs one configuration on every sequence of a unit, in
both arms; presets follow the platform of each sequence. Everything not listed is the upstream
default.}
\label{tab:params}
\scriptsize
\setlength{\tabcolsep}{3pt}
\begin{tabular}{@{}lp{0.76\columnwidth}@{}}
\toprule
Method & Settings \\
\midrule
CIO-LIO & Upstream; its authors' Oxford Spires preset (no initialization phase) on that dataset. \\
DLIO & Upstream everywhere. \\
FAST-LIO2 & Voxel \SI{0.3}{m} (\SI{0.5}{m} on cars); local map cube of 500 or \SI{1000}{m} and
detection range of 100 or \SI{150}{m} by platform; blind distance \SI{1.0}{m} (\SI{0.5}{m} on
BotanicGarden); every point of each sweep, where the upstream launch files keep one in three
(Livox) or four (spinning LiDARs). \\
GLIM & iVox resolution \SI{0.5}{m} (upstream \SI{1.0}{m}); far range 100 or \SI{150}{m}; on
BotanicGarden, 20 neighbors and \SI{0.3}{m}, chosen on sequences of that dataset. \\
MOLA-LIO & One configuration: fixed-lag smoother with IMU preintegration and bias states,
dual-layer local map (points and voxel statistics). By platform only: minimum range \SI{1.0}{m}
on GrandTour; a spherical minimum-range region on hand-held rigs and NTU VIRAL; two scans per
location on Livox sensors. MOLA-LIO-CV: the same, with the IMU-driven prediction instead of the
smoother. \\
\bottomrule
\end{tabular}
\end{table}

\begin{table}[p]
\centering
\caption{Bend $K$ on the published recordings (deg per \SI{100}{m}; positive: a bowl): median
[range] over the sequences that each method passes. Seq.: sequences passed by at least one method.
Same sign: sequences on which all methods agree in sign, of those with at least two bends. Lower group: units not corrected (\cref{sect:results.uncorrected}); $K$ kept only where its standard error
is at most 0.5. $^{a}$Not one of the twelve datasets of the benchmark. $^{b}$Not part of the
calibration campaign; not corrected.}
\label{tab:bend}
\footnotesize\setlength{\tabcolsep}{3pt}%
\resizebox{\ifdim\width>\linewidth\linewidth\else\width\fi}{!}{%
\begin{tabular}{@{}lr*{5}{r}r@{}}
\toprule
Unit & Seq. & Same sign & CIO-LIO & DLIO & FAST-LIO2 & GLIM & MOLA-LIO \\
\midrule
Odyssey & 13 & 13/13 & $-0.41$ & $-0.52$ & $-0.34$ & $-0.24$ & $-0.39$ \\*
\quad OS1-128 &  &  & {\scriptsize[$-0.54$, $-0.31$]} & {\scriptsize[$-0.65$, $-0.28$]} & {\scriptsize[$-0.61$, $-0.17$]} & {\scriptsize[$-0.31$, $-0.14$]} & {\scriptsize[$-0.53$, $-0.29$]} \\[2pt]
VBR car & 4 & 4/4 & $+0.51$ & $+0.40$ & $+0.46$ & $+0.34$ & $+0.46$ \\*
\quad OS1-64 &  &  & {\scriptsize[$+0.47$, $+0.54$]} & {\scriptsize[$+0.39$, $+0.45$]} & {\scriptsize[$+0.39$, $+0.57$]} & {\scriptsize[$+0.25$, $+0.39$]} & {\scriptsize[$+0.44$, $+0.47$]} \\[2pt]
VBR backpack & 4 & 4/4 & $-0.82$ & $-1.06$ & $-0.43$ & $-0.63$ & $-0.87$ \\*
\quad OS0-128 &  &  & {\scriptsize[$-1.10$, $-0.17$]} & {\scriptsize[$-1.16$, $-0.37$]} & {\scriptsize[$-0.75$, $-0.15$]} & {\scriptsize[$-0.75$, $-0.17$]} & {\scriptsize[$-1.02$, $-0.44$]} \\[2pt]
GrandTour & 4 & 4/4 & $+0.27$ & $+0.27$ & $+0.21$ & $+0.16$ & $+0.25$ \\*
\quad Hesai XT32 &  &  & {\scriptsize[$+0.11$, $+0.42$]} & {\scriptsize[$+0.04$, $+0.62$]} & {\scriptsize[$+0.10$, $+0.29$]} & {\scriptsize[$+0.12$, $+0.20$]} & {\scriptsize[$+0.09$, $+0.43$]} \\[2pt]
Newer College 2020 & 2 & 2/2 & $+0.44$ & $+0.51$ & $+0.31$ & $+0.30$ & $+0.40$ \\*
\quad OS1-64 &  &  & {\scriptsize[$+0.41$, $+0.46$]} & {\scriptsize[$+0.49$, $+0.52$]} & {\scriptsize[$+0.31$, $+0.32$]} & {\scriptsize[$+0.30$, $+0.31$]} & {\scriptsize[$+0.37$, $+0.42$]} \\[2pt]
FoMo & 12 & 12/12 & $+0.29$ & $+0.32$ & $+0.21$ & $+0.21$ & $+0.20$ \\*
\quad Ruby Plus$^{a}$ &  &  & {\scriptsize[$+0.24$, $+0.35$]} & {\scriptsize[$+0.20$, $+0.38$]} & {\scriptsize[$+0.12$, $+0.27$]} & {\scriptsize[$+0.14$, $+0.35$]} & {\scriptsize[$+0.14$, $+0.27$]} \\[2pt]
MCD ATV & 3 & 3/3 & $+1.06$ & $+1.26$ & $+0.87$ & $+0.61$ & $+0.98$ \\*
\quad OS1-128 &  &  & {\scriptsize[$+1.00$, $+1.10$]} & {\scriptsize[$+1.02$, $+1.28$]} & {\scriptsize[$+0.79$, $+0.88$]} & {\scriptsize[$+0.59$, $+0.67$]} & {\scriptsize[$+0.96$, $+1.06$]} \\[2pt]
MCD hand-held & 6 & 6/6 & $+0.47$ & $+0.64$ & $+0.52$ & $+0.30$ & $+0.55$ \\*
\quad OS1-64$^{b}$ &  &  & {\scriptsize[$+0.46$, $+0.58$]} & {\scriptsize[$+0.60$, $+0.78$]} & {\scriptsize[$+0.45$, $+0.62$]} & {\scriptsize[$+0.26$, $+0.32$]} & {\scriptsize[$+0.51$, $+0.59$]} \\[2pt]
\midrule
Oxford Spires & 13 & 12/13 & $+0.35$ & $+1.06$ & $+0.43$ & $+0.23$ & $+0.55$ \\*
\quad Hesai QT64 &  &  & {\scriptsize[$-0.53$, $+0.70$]} & {\scriptsize[$-1.35$, $+2.13$]} & {\scriptsize[$-0.42$, $+0.77$]} & {\scriptsize[$-0.25$, $+0.80$]} & {\scriptsize[$-0.42$, $+1.20$]} \\[2pt]
Newer College 2021 & 12 & 9/11 & $+0.45$ & $+0.49$ & $+0.50$ & $+0.28$ & $+0.50$ \\*
\quad OS0-128 &  &  & {\scriptsize[$-0.02$, $+0.91$]} & {\scriptsize[$-0.11$, $+0.94$]} & {\scriptsize[$-0.50$, $+1.06$]} & {\scriptsize[$+0.14$, $+0.51$]} & {\scriptsize[$+0.20$, $+0.79$]} \\[2pt]
BotanicGarden & 7 & 5/7 & $+0.22$ & $+0.93$ & $+0.58$ & $+0.59$ & $+0.36$ \\*
\quad VLP-16 &  &  & {\scriptsize[$+0.04$, $+0.53$]} & {\scriptsize[$+0.56$, $+1.01$]} & {\scriptsize[$-0.34$, $+1.05$]} & {\scriptsize[$-0.14$, $+0.77$]} & {\scriptsize[$+0.17$, $+0.39$]} \\[2pt]
BotanicGarden & 7 & 3/5 & $+0.28$ & -- & -- & $+0.28$ & $+0.24$ \\*
\quad Livox Avia &  &  & {\scriptsize[$-0.41$, $+0.61$]} &  &  & {\scriptsize[$-0.06$, $+0.87$]} & {\scriptsize[$-0.14$, $+0.62$]} \\[2pt]
GEODE & 6 & 2/3 & $-0.16$ & $-0.51$ & $-0.25$ & $+0.06$ & $-0.34$ \\*
\quad VLP-16 &  &  & {\scriptsize[$-0.42$, $+1.02$]} & {\scriptsize[$-0.81$, $-0.46$]} & {\scriptsize[$-0.29$, $-0.20$]} &  & {\scriptsize[$-0.54$, $-0.26$]} \\[2pt]
GEODE & 3 & 1/2 & $+0.92$ & $+0.64$ & $+0.36$ & $+0.40$ & $+0.91$ \\*
\quad OS1-64 &  &  &  & {\scriptsize[$+0.30$, $+0.97$]} & {\scriptsize[$-0.06$, $+0.78$]} & {\scriptsize[$+0.02$, $+0.53$]} &  \\[2pt]
GEODE & 3 & 0/1 & $-0.33$ & $-0.20$ & $-0.17$ & $+0.07$ & $-0.13$ \\*
\quad Livox Avia &  &  &  &  &  &  &  \\[2pt]
Hilti 2022 & 16 & 5/6 & $-0.46$ & $-0.33$ & $-0.30$ & $-0.16$ & $-0.31$ \\*
\quad PandarXT-32 &  &  & {\scriptsize[$-0.91$, $-0.30$]} & {\scriptsize[$-0.35$, $-0.12$]} & {\scriptsize[$-0.55$, $-0.18$]} & {\scriptsize[$-0.23$, $+0.54$]} & {\scriptsize[$-0.51$, $+0.89$]} \\[2pt]
NTU VIRAL & 9 & 4/6 & -- & $-0.15$ & -- & $+0.12$ & $-0.29$ \\*
\quad OS1-16 &  &  &  & {\scriptsize[$-0.69$, $+0.25$]} &  & {\scriptsize[$-0.19$, $+0.43$]} & {\scriptsize[$-0.69$, $-0.06$]} \\[2pt]
\bottomrule
\end{tabular}}

\end{table}

\begin{table*}[t]
\centering
\caption{KITTI odometry benchmark, APE (m) per sequence on the scans as corrected in elevation by
the usual loaders (Corr.) and uncorrected (Uncorr.), within each method; summary in
\cref{tab:kitti}.}
\label{tab:kitti_seq}
\resizebox{\ifdim\width>\linewidth\linewidth\else\width\fi}{!}{%
\begin{tabular}{@{}l*{4}{rr}@{}}
\toprule
 & \multicolumn{2}{c}{CIO-LIO} & \multicolumn{2}{c}{DLIO} & \multicolumn{2}{c}{GLIM} & \multicolumn{2}{c}{MOLA-LIO-CV} \\
\cmidrule(lr){2-3} \cmidrule(lr){4-5} \cmidrule(lr){6-7} \cmidrule(lr){8-9}
Seq. & Corr. & Uncorr. & Corr. & Uncorr. & Corr. & Uncorr. & Corr. & Uncorr. \\
\midrule
00 & fail & fail & \num{2.604} & \num{4.405} & \num{4.653} & \num{5.108} & \num{3.990} & \num{4.009} \\
01 & fail & \num{29.8} & \num{8.971} & \num{23.6} & \num{1.909} & \num{22.0} & \num{1.969} & \num{26.2} \\
02 & \num{41.0} & fail & \num{5.048} & \num{7.099} & \num{6.511} & \num{8.263} & \num{5.409} & \num{7.577} \\
03 & \num{0.533} & \num{4.735} & \num{0.848} & \num{1.143} & \num{0.708} & \num{0.998} & \num{0.713} & \num{1.062} \\
04 & \num{3.438} & fail & \num{0.166} & \num{0.428} & \num{0.231} & \num{0.474} & \num{0.222} & \num{0.619} \\
05 & \num{1.491} & \num{3.709} & \num{1.404} & \num{2.119} & \num{1.603} & \num{2.260} & \num{1.180} & \num{2.136} \\
06 & fail & fail & \num{0.359} & \num{0.976} & \num{0.387} & \num{0.945} & \num{0.322} & \num{1.059} \\
07 & \num{6.492} & \num{0.463} & \num{0.335} & \num{0.474} & \num{0.372} & \num{0.515} & \num{0.382} & \num{0.553} \\
08 & \num{56.4} & \num{4.708} & \num{3.167} & \num{3.622} & \num{2.603} & \num{4.004} & \num{2.201} & \num{4.525} \\
09 & \num{1.672} & \num{2.501} & \num{4.927} & \num{4.859} & \num{1.408} & \num{2.254} & \num{1.114} & \num{2.228} \\
10 & \num{1.507} & \num{2.820} & \num{0.693} & \num{2.293} & \num{0.909} & \num{2.242} & \num{0.796} & \num{2.378} \\
\midrule
Uncorr./corr. & \multicolumn{2}{c}{\num{0.85}} & \multicolumn{2}{c}{\num{1.75}} & \multicolumn{2}{c}{\num{1.92}} & \multicolumn{2}{c}{\num{2.27}} \\
Median & \multicolumn{2}{c}{\num{1.68}} & \multicolumn{2}{c}{\num{1.51}} & \multicolumn{2}{c}{\num{1.54}} & \multicolumn{2}{c}{\num{2.00}} \\
Uncorr. worse & \multicolumn{2}{c}{4/6} & \multicolumn{2}{c}{10/11} & \multicolumn{2}{c}{11/11} & \multicolumn{2}{c}{11/11} \\
\midrule
Bend, corr. & \multicolumn{2}{c}{$0.00$ {\scriptsize ($-0.06$ to $+0.05$)}} & \multicolumn{2}{c}{$+0.09$ {\scriptsize ($+0.01$ to $+0.26$)}} & \multicolumn{2}{c}{$+0.03$ {\scriptsize ($+0.01$ to $+0.09$)}} & \multicolumn{2}{c}{$0.00$ {\scriptsize ($-0.03$ to $+0.03$)}} \\
Bend, uncorr. & \multicolumn{2}{c}{$-0.77$ {\scriptsize ($-0.84$ to $-0.64$)}} & \multicolumn{2}{c}{$-0.76$ {\scriptsize ($-0.91$ to $+0.32$)}} & \multicolumn{2}{c}{$-0.69$ {\scriptsize ($-0.79$ to $+0.33$)}} & \multicolumn{2}{c}{$-0.75$ {\scriptsize ($-0.87$ to $+0.46$)}} \\
\bottomrule
\end{tabular}}

\end{table*}

\begin{table}[p]
\centering
\caption{Held-out sequences of each corrected unit (under its name, the dose of its copies; for the VBR car, see \cref{sect:results.nulls}), within each
method: corrected copy against published recording. $n$: sequences passed on both; $k$: of those,
the ones with the lower error on the corrected copy; Ratio: corrected over published, geometric
mean; shaded: above 1. $K$: median bend (deg per \SI{100}{m}). $^{a}$On VBR, after removing a
quadratic surface (\cref{sect:setup.metrics}). $^{b}$VBR only (\cref{sect:setup.metrics}).
$^{c}$One sequence fails on both. MOLA-LIO-CV, a variant of
MOLA-LIO, is shown for reference and left out of every pooled number.}
\label{tab:effect}
\scriptsize\setlength{\tabcolsep}{4pt}%
\setlength{\aboverulesep}{1pt}\setlength{\belowrulesep}{1pt}%
\resizebox{\ifdim\width>\linewidth\linewidth\else\width\fi}{!}{%
\begin{tabular}{@{}llr*{4}{rr}rr@{}}
\toprule
 & & & \multicolumn{2}{c}{APE} & \multicolumn{2}{c}{Horizontal APE} & \multicolumn{2}{c}{$z$ error$^{a}$} & \multicolumn{2}{c}{Tilt vs INS$^{b}$} & \multicolumn{2}{c}{$K$ (deg/100\,m)} \\
\cmidrule(lr){4-5} \cmidrule(lr){6-7} \cmidrule(lr){8-9} \cmidrule(lr){10-11} \cmidrule(lr){12-13}
Unit & Method & $n$ & $k$ & Ratio & $k$ & Ratio & $k$ & Ratio & $k$ & Ratio & Published & Corrected \\
\midrule
Odyssey & CIO-LIO & 7 & 3 & \cellcolor{black!10}\num{1.14} & 3 & \cellcolor{black!10}\num{1.23} & 4 & \num{0.53} & \multicolumn{2}{c}{} & $-0.44$ & $+0.03$ \\
$+0.101$\,deg & DLIO & 7 & 6 & \num{0.83} & 5 & \num{0.93} & 4 & \num{0.54} & \multicolumn{2}{c}{} & $-0.59$ & $-0.02$ \\
 & FAST-LIO2 & 7 & 6 & \num{0.90} & 5 & \num{0.94} & 4 & \num{0.60} & \multicolumn{2}{c}{} & $-0.45$ & $+0.06$ \\
 & GLIM & 7 & 2 & \num{0.92} & 3 & \cellcolor{black!10}\num{1.04} & 4 & \num{0.64} & \multicolumn{2}{c}{} & $-0.27$ & $+0.02$ \\
 & MOLA-LIO & 7 & 5 & \num{0.87} & 5 & \num{0.98} & 5 & \num{0.61} & \multicolumn{2}{c}{} & $-0.45$ & $+0.02$ \\
 & MOLA-LIO-CV & 7 & 4 & \num{0.89} & 4 & \num{1.00} & 5 & \num{0.63} & \multicolumn{2}{c}{} & $-0.45$ & $+0.02$ \\
\midrule
VBR car & CIO-LIO & 2 & 0 & \cellcolor{black!10}\num{1.22} & 0 & \cellcolor{black!10}\num{1.13} & 1 & \num{0.97} & 2 & \num{0.32} & $+0.51$ & $+0.10$ \\
$-0.083$\,deg & DLIO & 2 & 0 & \cellcolor{black!10}\num{1.16} & 1 & \cellcolor{black!10}\num{1.02} & 1 & \cellcolor{black!10}\num{1.78} & 2 & \num{0.36} & $+0.39$ & $-0.02$ \\
 & FAST-LIO2 & 2 & 0 & \cellcolor{black!10}\num{1.22} & 0 & \cellcolor{black!10}\num{1.06} & 0 & \cellcolor{black!10}\num{1.54} & 2 & \num{0.35} & $+0.50$ & $+0.19$ \\
 & GLIM & 2 & 0 & \cellcolor{black!10}\num{1.14} & 1 & \cellcolor{black!10}\num{1.09} & 1 & \num{0.95} & 2 & \num{0.25} & $+0.35$ & $+0.04$ \\
 & MOLA-LIO & 2 & 1 & \cellcolor{black!10}\num{1.15} & 0 & \cellcolor{black!10}\num{1.04} & 1 & \cellcolor{black!10}\num{1.01} & 2 & \num{0.17} & $+0.45$ & $+0.04$ \\
 & MOLA-LIO-CV & 2 & 0 & \cellcolor{black!10}\num{1.22} & 0 & \cellcolor{black!10}\num{1.10} & 1 & \num{0.99} & 2 & \num{0.21} & $+0.44$ & $+0.03$ \\
\midrule
VBR backpack & CIO-LIO & 3 & 1 & \num{1.00} & 0 & \cellcolor{black!10}\num{1.49} & 2 & \num{0.78} & 3 & \num{0.74} & $-0.65$ & $+0.38$ \\
$+0.122$\,deg & DLIO & 3 & 1 & \cellcolor{black!10}\num{1.14} & 0 & \cellcolor{black!10}\num{1.41} & 1 & \cellcolor{black!10}\num{1.78} & 2 & \num{0.70} & $-1.06$ & $+0.20$ \\
 & FAST-LIO2 & 3 & 2 & \cellcolor{black!10}\num{1.01} & 1 & \cellcolor{black!10}\num{1.09} & 2 & \num{0.78} & 2 & \num{0.69} & $-0.21$ & $+0.50$ \\
 & GLIM & 3 & 2 & \num{0.90} & 2 & \num{0.98} & 2 & \num{0.89} & 3 & \num{0.76} & $-0.57$ & $+0.15$ \\
 & MOLA-LIO & 3 & 1 & \num{0.83} & 1 & \cellcolor{black!10}\num{1.03} & 2 & \num{0.80} & 3 & \num{0.72} & $-0.79$ & $+0.28$ \\
 & MOLA-LIO-CV & 3 & 1 & \num{0.76} & 1 & \cellcolor{black!10}\num{1.05} & 2 & \num{0.71} & 3 & \num{0.73} & $-0.77$ & $+0.31$ \\
\midrule
GrandTour & CIO-LIO & 3 & 1 & \num{0.93} & 0 & \cellcolor{black!10}\num{1.06} & 2 & \num{0.71} & \multicolumn{2}{c}{} & $+0.33$ & $-0.07$ \\
$-0.075$\,deg & DLIO & 3 & 3 & \num{0.95} & 1 & \cellcolor{black!10}\num{1.03} & 2 & \num{0.75} & \multicolumn{2}{c}{} & $+0.14$ & $-0.12$ \\
 & FAST-LIO2 & 3 & 3 & \num{0.81} & 2 & \num{0.99} & 2 & \num{0.49} & \multicolumn{2}{c}{} & $+0.27$ & $-0.07$ \\
 & GLIM & 3 & 3 & \num{0.83} & 2 & \num{0.94} & 2 & \num{0.69} & \multicolumn{2}{c}{} & $+0.13$ & $-0.03$ \\
 & MOLA-LIO & 3 & 3 & \num{0.75} & 1 & \cellcolor{black!10}\num{1.02} & 2 & \num{0.53} & \multicolumn{2}{c}{} & $+0.31$ & $-0.08$ \\
 & MOLA-LIO-CV & 3 & 3 & \num{0.75} & 0 & \cellcolor{black!10}\num{1.03} & 2 & \num{0.54} & \multicolumn{2}{c}{} & $+0.32$ & $-0.06$ \\
\midrule
Newer College 2020 & CIO-LIO & 1 & 1 & \num{0.87} & 1 & \num{0.87} & 1 & \num{0.41} & \multicolumn{2}{c}{} & $+0.46$ & $+0.06$ \\
$-0.110$\,deg & DLIO & 1 & 1 & \num{0.69} & 1 & \num{0.89} & 1 & \num{0.37} & \multicolumn{2}{c}{} & $+0.52$ & $+0.07$ \\
 & FAST-LIO2 & 1 & 1 & \num{0.87} & 1 & \num{0.96} & 1 & \num{0.47} & \multicolumn{2}{c}{} & $+0.32$ & $+0.04$ \\
 & GLIM & 1 & 1 & \num{0.97} & 1 & \num{0.97} & 1 & \num{0.73} & \multicolumn{2}{c}{} & $+0.31$ & $+0.05$ \\
 & MOLA-LIO & 1 & 1 & \num{0.75} & 1 & \num{0.91} & 1 & \num{0.37} & \multicolumn{2}{c}{} & $+0.42$ & $+0.04$ \\
 & MOLA-LIO-CV & 1 & 1 & \num{0.77} & 1 & \num{0.92} & 1 & \num{0.40} & \multicolumn{2}{c}{} & $+0.47$ & $+0.09$ \\
\midrule
FoMo & CIO-LIO & 11 & 11 & \num{0.74} & 9 & \num{0.93} & 11 & \num{0.44} & \multicolumn{2}{c}{} & $+0.29$ & $+0.01$ \\
$-0.114$\,deg & DLIO & 10$^{c}$ & 10 & \num{0.67} & 9 & \num{0.85} & 10 & \num{0.45} & \multicolumn{2}{c}{} & $+0.30$ & $+0.01$ \\
 & FAST-LIO2 & 11 & 11 & \num{0.88} & 11 & \num{0.91} & 11 & \num{0.59} & \multicolumn{2}{c}{} & $+0.21$ & $+0.01$ \\
 & GLIM & 11 & 11 & \num{0.83} & 11 & \num{0.86} & 11 & \num{0.52} & \multicolumn{2}{c}{} & $+0.21$ & $+0.04$ \\
 & MOLA-LIO & 11 & 11 & \num{0.83} & 10 & \num{0.94} & 11 & \num{0.55} & \multicolumn{2}{c}{} & $+0.20$ & $0.00$ \\
 & MOLA-LIO-CV & 11 & 11 & \num{0.83} & 9 & \num{0.94} & 11 & \num{0.55} & \multicolumn{2}{c}{} & $+0.21$ & $0.00$ \\
\midrule
MCD ATV & CIO-LIO & 2 & 2 & \num{0.83} & 1 & \num{0.96} & 2 & \num{0.10} & \multicolumn{2}{c}{} & $+1.03$ & $+0.01$ \\
$-0.238$\,deg & DLIO & 2 & 2 & \num{0.84} & 1 & \num{1.00} & 2 & \num{0.29} & \multicolumn{2}{c}{} & $+1.14$ & $-0.02$ \\
 & FAST-LIO2 & 2 & 2 & \num{0.71} & 1 & \num{0.95} & 2 & \num{0.08} & \multicolumn{2}{c}{} & $+0.83$ & $+0.05$ \\
 & GLIM & 2 & 2 & \num{0.78} & 2 & \num{0.91} & 2 & \num{0.17} & \multicolumn{2}{c}{} & $+0.60$ & $+0.01$ \\
 & MOLA-LIO & 2 & 2 & \num{0.76} & 2 & \num{0.90} & 2 & \num{0.08} & \multicolumn{2}{c}{} & $+1.02$ & $+0.03$ \\
 & MOLA-LIO-CV & 2 & 2 & \num{0.71} & 2 & \num{0.91} & 2 & \num{0.13} & \multicolumn{2}{c}{} & $+1.01$ & $+0.02$ \\
\midrule
\multicolumn{13}{@{}l}{\textit{Pooled over the five units with a level reference (Odyssey, GrandTour, Newer College 2020, FoMo, MCD); $K$: median of $|K|$}} \\
\midrule
All & CIO-LIO & 24 & 18 & \num{0.88} & 14 & \cellcolor{black!10}\num{1.03} & 20 & \num{0.44} & \multicolumn{2}{c}{} & $0.34$ & $0.02$ \\
All & DLIO & 23 & 22 & \num{0.77} & 17 & \num{0.91} & 19 & \num{0.49} & \multicolumn{2}{c}{} & $0.34$ & $0.04$ \\
All & FAST-LIO2 & 24 & 23 & \num{0.86} & 20 & \num{0.93} & 20 & \num{0.49} & \multicolumn{2}{c}{} & $0.26$ & $0.05$ \\
All & GLIM & 24 & 19 & \num{0.86} & 19 & \num{0.93} & 20 & \num{0.53} & \multicolumn{2}{c}{} & $0.22$ & $0.03$ \\
All & MOLA-LIO & 24 & 22 & \num{0.82} & 19 & \num{0.96} & 21 & \num{0.47} & \multicolumn{2}{c}{} & $0.27$ & $0.02$ \\
All & MOLA-LIO-CV & 24 & 21 & \num{0.82} & 16 & \num{0.96} & 21 & \num{0.50} & \multicolumn{2}{c}{} & $0.28$ & $0.02$ \\
\bottomrule
\end{tabular}}

\end{table}

\subsection{Lever arm of the accelerometer}
\label{sect:appendix.lever}

The bend is scored with the acceleration of the origin of the trajectory. The
acceleration of the accelerometer differs from it by $\ddot{\mathbf{R}}\mathbf{r}$, where
$\mathbf{r}$ is the position of the accelerometer in the body frame of the trajectory. We scored
every trajectory again with $\mathbf{r}$ taken from the published extrinsics of each recording,
the same blocks and the same fit, and with $\mathbf{r}=\mathbf{0}$ the computation reproduces
every bend of the paper. The change $\Delta K$ is mostly not systematic: the block mean of
$\ddot{\mathbf{R}}\mathbf{r}$ is the change of the lever-arm velocity across the block, divided
by its duration, so it depends on where the blocks start, and moving them by a few seconds can
flip its sign. The nulls and held-out medians were computed again with the $\Delta K$
of each run; a null moves by $\Delta K/\gamma$ because $\Delta K$ is the same at every dose. With the
blocks of the paper, one null of FoMo then lies 0.021\,deg from the median of the five instead of
0.013; with $\Delta K$ averaged over 20 placements of the blocks, 0.013. Fitting $\mathbf{r}$
against the reference trajectories recovers the published lever arms within about 0.2\,m (within
3\,cm on GrandTour), and using the fitted ones moves the corrections by at most 0.005\,deg.

\begin{table}[t]
\centering
\caption{Effect of the lever arm of the accelerometer, not modeled by the scorer. $|\mathbf{r}|$: distance from the origin of the trajectory to the accelerometer. Traj.: trajectories
scored. $|\Delta K|$: change of the bend
on the scored trajectories (at least four blocks and a standard error of $K$ of at most
0.5\,deg per \SI{100}{m}), deg per \SI{100}{m}. Shifts of the correction of the unit and of the
median of its held-out nulls (deg), with the blocks of the paper; with $\Delta K$ averaged over 20
placements of the blocks they are at most 0.002 and 0.004 (FoMo). $^{a}$Not published (the IMU
stream is given in the LiDAR frame); fitted against the reference trajectory. $^{b}$Two body
frames: the sensor box and the prism. $^{c}$The trajectories are those of the IMU.}
\label{tab:lever}
\scriptsize
\setlength{\tabcolsep}{4pt}
\begin{tabular}{@{}lrrrrrr@{}}
\toprule
 & & & \multicolumn{2}{c}{$|\Delta K|$} & \multicolumn{2}{c}{Shift (deg)} \\
\cmidrule(lr){4-5}\cmidrule(lr){6-7}
Dataset & $|\mathbf{r}|$ (m) & Traj. & Median & Max. & Correction & Held-out \\
\midrule
Odyssey & 0.06$^{a}$ & 163 & 0.0002 & 0.0020 & $0.000$ & $0.000$ \\
VBR car & 0.61 & 48 & 0.0001 & 0.0006 & $0.000$ & $0.000$ \\
VBR backpack & 0.61 & 55 & 0.0009 & 0.0030 & $0.000$ & $0.000$ \\
GrandTour & 0.33, 0.40$^{b}$ & 59 & 0.0025 & 0.0176 & $+0.006$ & $0.000$ \\
Newer College 2020 & 0.10 & 29 & 0.0000 & 0.0001 & $0.000$ & $0.000$ \\
FoMo & 0.91 & 168 & 0.0077 & 0.0218 & $-0.004$ & $0.000$ \\
MCD (ATV, hand-held) & 0$^{c}$ & 66 & 0 & 0 & $0$ & $0$ \\
\midrule
Oxford Spires & 0.06 & 65 & 0.0005 & 0.0044 & & \\
Newer College 2021 & 0.08 & 55 & 0.0050 & 0.0222 & & \\
BotanicGarden & 0.18 & 45 & 0.0004 & 0.0148 & & \\
GEODE & 0 to 0.60 & 29 & 0.0000 & 0.0081 & & \\
Hilti 2022 & 0 to 0.21 & 21 & 0.0067 & 0.0534 & & \\
NTU VIRAL & 0.40 & 16 & 0.0279 & 0.1369 & & \\
\bottomrule
\end{tabular}
\end{table}

\subsection{Bias of the accelerometer}
\label{sect:appendix.imubias}

The bend is measured against the
accelerometer of the recording, whose reading carries a tilt of its own: a bias $\beta$ along a horizontal axis tilts it by
$\beta/g$, 0.057\,deg per mg. A constant bias acts as a misalignment, a
term of the fit (\cref{eq:bend}), so only a bias that changes during the recording can reach $K$,
and only through the part of its change that follows the position. We added synthetic tilts of
0.05\,deg to the accelerometer of each fit sequence, in the body frame, and repeated the scoring,
the nulls and the correction (\cref{tab:imubias}). A constant tilt moves no correction. A ramp over
the sequence, or a warm-up that decays with a time constant of \SI{300}{s}, moves the nulls by at
most 0.007\,deg. Random walks with an RMS of 0.025\,deg per axis move the corrections by up to
0.017\,deg (95th percentile) on GrandTour and FoMo, whose trajectories stay within about
\SI{60}{m} of their center and whose bend builds a tilt of only 0.24 to 0.29\,deg across them, and
by at most 0.005\,deg on the other units, where that tilt is 1 to 5\,deg. Refitting the published
runs with a free body-frame tilt that drifts linearly in time, or decays as a warm-up, moves the
corrections by at most 0.007\,deg, except on Newer College 2020.

There, the reference trajectory, registered to a terrestrial laser scan, shows that the
accelerometer drifts. Its tilt against the reference, in the body frame, starts about 0.9\,deg
from its mean, falls by about 1\,deg in the first \SI{6}{min}, and then drifts by a few tenths of
a degree more (1.4\,deg over the \SI{25}{min} in a linear fit), as the reading of an IMU that warms
up does; the accelerometer is the IMU inside the LiDAR. A warm-up term with a time constant of 300
to \SI{600}{s} more than halves the scatter of the block means about the fit (0.30 to 0.13\,deg),
and the bend of the reference against the accelerometer goes from $-0.175$ to $-0.015$\,deg per
\SI{100}{m}. With that term, the correction of the unit moves from $-0.110$ to $-0.145$\,deg
($-0.130$ with a linear drift), toward the nulls against the reference attitude and of the
held-out sequence (\cref{sect:results.nulls}), and within the uncertainty of the unit, $\pm0.040$.
The published correction is kept, as the median of the five nulls of the fit sequence by the
procedure of \cref{sect:method.estimation}. The references of the other datasets drift by at most
0.14\,deg against their accelerometers, errors of their own attitude included, except on the eight
blocks of KITTI's sequence 09, where the drift term is weakly determined (0.33\,deg) and moves the
correction by 0.004\,deg.

\begin{table}[t]
\centering
\caption{Sensitivity of the corrections to a bias of the accelerometer, on the fit sequence of
each unit (deg). Min.: length of the sequence (minutes). Tilt: the tilt that the bend builds
across the trajectory as recorded (median $|K|$ of the methods times the diameter of the area of
the blocks). Injected: a body-frame tilt of the accelerometer of 0.05\,deg, constant (shift of the
correction), as a ramp over the sequence or a warm-up with a time constant of \SI{300}{s} (largest
shift of a null over the two axes), or as random walks with an RMS of 0.025\,deg per axis (95th
percentile of the shift of the correction over 200 draws). Drift term: shift of the correction
when the fit has a free body-frame tilt that drifts linearly in time or decays with a time
constant of \SI{300}{s}. Reference drift: the linear drift over the sequence of the tilt of the
dataset's reference trajectory against the same accelerometer (--: no reference attitude). Lines
fitted unweighted. $^{a}$The reference bends with the LiDAR (\cref{sect:discussion}). $^{b}$Eight
blocks: the drift terms are weakly determined.}
\label{tab:imubias}
\scriptsize
\setlength{\tabcolsep}{4pt}
\begin{tabular}{@{}lrrrrrrrr@{}}
\toprule
 & & & \multicolumn{3}{c}{Injected, 0.05\,deg} & \multicolumn{2}{c}{Drift term} & Reference \\
\cmidrule(lr){4-6}\cmidrule(lr){7-8}\cmidrule(lr){9-9}
Unit & Min. & Tilt & Const. & Ramp, warm-up & Random & Linear & Warm-up & drift \\
\midrule
Odyssey & 5 & 4.74 & 0.000 & 0.001 & 0.002 & $-0.001$ & $-0.005$ & 0.07 \\
VBR car & 10 & 1.72 & 0.000 & 0.001 & 0.002 & $+0.002$ & $+0.002$ & 0.05$^{a}$ \\
VBR backpack & 19 & 2.03 & 0.000 & 0.001 & 0.001 & $-0.001$ & $-0.003$ & 0.14$^{a}$ \\
GrandTour & 6 & 0.24 & 0.000 & 0.007 & 0.015 & $+0.004$ & $+0.001$ & 0.01 \\
Newer College 2020 & 25 & 1.03 & 0.000 & 0.002 & 0.005 & $-0.020$ & $-0.035$ & 1.37 \\
FoMo & 4 & 0.29 & 0.000 & 0.006 & 0.017 & $+0.006$ & $+0.007$ & -- \\
MCD ATV & 10 & 4.99 & 0.000 & 0.001 & 0.002 & $0.000$ & $0.000$ & -- \\
KITTI raw & 3 & 4.18 & 0.000 & 0.001 & 0.002 & $+0.004$ & $+0.004$ & 0.33$^{b}$ \\
\bottomrule
\end{tabular}

\end{table}

\subsection{KITTI raw recordings}
\label{sect:appendix.kittiraw}

We converted the unsynchronized raw
recordings of KITTI, whose scans are not compensated for the motion, into one recording per
odometry sequence (00 to 02 and 04 to 10). Each scan starts at the rear of the car: the HDL-64E
spins clockwise seen from above, and the time of each point follows from its azimuth and the
start and end times of the sweep. The ring of each point follows from the elevation model of its laser $k$, $z = \rho \tan v_k + c_k$,
with $\rho$ the horizontal range of the point and $v_k$, $c_k$ the elevation angle and height of the
laser, a model that KITTI's points obey exactly. Compensating a raw scan for
the motion with the trajectory of the GPS/INS, to the instant the sensor faces forward,
reproduces the benchmark's scan within 1 to \SI{2}{cm}. The IMU stream is the specific force and
angular rate of the GPS/INS at \SI{100}{Hz}, with the lags of its channels removed (8.5\,ms for
the navigation solution, 16\,ms for the accelerometer, 68.5\,ms for the gyroscope), measured
against its attitude and against the rotation between consecutive scans. Its dropouts, of about
\SI{1.6}{s}, are kept as gaps (eight in sequence 00, five in 02, one in 05). The reference is the
pose of the GPS/INS in the LiDAR frame, within \SI{1}{cm} RMS of the benchmark's poses. The copies were written as for the other units, except that the doses on sequence 09 were set near
the published correction, $+0.21$\,deg, and at half of it, $+0.105$\,deg; the held-out sequences
were written at the correction rounded to 0.005\,deg, $+0.200$. DLIO's three runs on 09 were
repeated with a fix of a crash of its wrapper at shutdown, after the last scan. The APE ceiling of the
failure rule is \SI{60}{m}, as on the benchmark. These runs were judged with a stricter rule, at
least 95\,\% coverage and the ceiling alone; under the rule of \cref{sect:setup.metrics}, every
run keeps its outcome.

\begin{table*}[t]
\centering
\caption{KITTI raw recordings, held-out sequences: APE (m) of each method on the uncorrected
recording and on its copy at $+0.200$\,deg, and the median over the methods of the two-point nulls
of the sequence (deg). Sequence 04, \SI{400}{m} long, has one block and no bend.}
\label{tab:kitti_raw}
\scriptsize
\resizebox{\ifdim\width>\linewidth\linewidth\else\width\fi}{!}{
\begin{tabular}{@{}l*{5}{rr}r@{}}
\toprule
 & \multicolumn{2}{c}{CIO-LIO} & \multicolumn{2}{c}{DLIO} & \multicolumn{2}{c}{FAST-LIO2} & \multicolumn{2}{c}{GLIM} & \multicolumn{2}{c}{MOLA-LIO-CV} & \\
\cmidrule(lr){2-3} \cmidrule(lr){4-5} \cmidrule(lr){6-7} \cmidrule(lr){8-9} \cmidrule(lr){10-11}
Seq. & Uncorr. & Corr. & Uncorr. & Corr. & Uncorr. & Corr. & Uncorr. & Corr. & Uncorr. & Corr. & Null \\
\midrule
00 & fail & fail & fail & fail & fail & fail & \num{4.781} & \num{4.367} & \num{5.957} & \num{5.127} & $+0.202$ \\
01 & fail & fail & \num{24.8} & \num{1.587} & fail & fail & \num{23.0} & \num{1.944} & fail & fail & $+0.201$ \\
02 & \num{10.1} & \num{11.2} & fail & fail & fail & fail & \num{8.499} & \num{7.535} & \num{9.187} & \num{7.006} & $+0.204$ \\
04 & fail & fail & fail & fail & \num{0.443} & \num{0.253} & \num{0.494} & \num{0.253} & fail & fail & -- \\
05 & \num{13.0} & \num{13.5} & fail & fail & fail & fail & \num{2.445} & \num{1.672} & \num{2.351} & \num{1.731} & $+0.203$ \\
06 & \num{8.194} & \num{10.3} & \num{1.064} & \num{0.343} & \num{0.915} & \num{0.315} & \num{0.978} & \num{0.407} & \num{3.335} & \num{9.340} & $+0.170$ \\
07 & \num{0.453} & \num{0.351} & \num{0.525} & \num{0.438} & \num{0.855} & \num{0.544} & \num{0.496} & \num{0.411} & \num{0.458} & \num{0.355} & $+0.209$ \\
08 & \num{4.549} & \num{2.770} & \num{4.743} & \num{2.898} & \num{4.057} & \num{2.537} & \num{4.284} & \num{2.838} & \num{23.5} & \num{18.2} & $+0.197$ \\
10 & \num{3.037} & \num{1.782} & \num{2.609} & \num{0.904} & \num{2.001} & \num{0.739} & \num{2.207} & \num{0.930} & \num{2.346} & \num{0.905} & $+0.202$ \\
\bottomrule
\end{tabular}
}
\end{table*}

\end{document}